\documentclass[12pt]{article}
\usepackage[T1]{fontenc}
\usepackage[utf8]{inputenc}
\usepackage[margin=1in]{geometry}
\usepackage{amsmath,amssymb,booktabs,longtable,array,calc,graphicx,xcolor}
\usepackage{tikz}
\usetikzlibrary{arrows.meta}
\definecolor{figcolor0}{HTML}{27658A}
\definecolor{figcolor1}{HTML}{2A887C}
\definecolor{figcolor2}{HTML}{B56832}
\newsavebox{\paperdiagrambox}
\newenvironment{paperdiagram}{\begin{lrbox}{\paperdiagrambox}}{%
  \end{lrbox}%
  \ifdim\wd\paperdiagrambox>\linewidth
    \resizebox{\linewidth}{!}{\usebox{\paperdiagrambox}}%
  \else
    \usebox{\paperdiagrambox}%
  \fi}
\usepackage{setspace}
\usepackage[hidelinks]{hyperref}
\hypersetup{pdfauthor={Alibek Kaliyev},pdftitle={Selective, Movement-Specific Karate Feedback: A Small-Data Machine-Learning Case Study}}
\title{Selective, Movement-Specific Karate Feedback:\\A Small-Data Machine-Learning Case Study}
\author{Alibek Kaliyev\\The University of Texas at Austin}
\date{December 13, 2026}
\begin{document}
\maketitle
\begin{abstract}
I investigate movement-specific karate feedback by separating when to assess, whether a fault is present and how to display a correction. On six development participants, each excluded from their own model's training, wrist height carries most of the observed punch-quality signal. Using a shared pool of 52 training labels, a simple cutoff reaches 92.2\% accuracy on assessed punch units, compared with 78.4\% for pose logistic regression and 88.2\% for a small 2D/3D model. The 2D/3D model produces fewer false-warning frames, although its unit-level differences from the other two models are not statistically established by paired tests. Adding 3D to two image-plane wrist coordinates leaves gated unit decisions unchanged and removes five false-warning frames from two acceptable sequences. The best of seven hikite models detects 12/13 low hands with one false warning among 57 acceptable hands, but its faults come from just two takes. Stance-depth detection fails and is disabled. An earlier prototype combines punch and hikite feedback on video, while correction targets have only example-specific validation.
\end{abstract}
\section{Introduction and research questions}\label{introduction-and-research-questions}

I started this project to support remote Goju-Ryu teaching. A recording lets an instructor revisit a performance, but the learner still needs to know which movement to inspect, what is wrong and how to change it. A whole-kata score cannot distinguish a punch aimed too low from a returning hand that should be raised. I wanted feedback at the relevant moment in the video, so a learner could use it between lessons. I focused on Gekisai Dai Ichi and gradually replaced whole-episode judgments with grades for specific movements and frames.

My grading separates the extended punching hand from the returning hand, or \emph{hikite}. For the upper-level punches reviewed here, a completed punch can be too low even when the arm is extended. For hikite, I judged whether the returning hand was high enough, using an above-belt position as a practical reference. Closeness to the torso is a separate issue that I deferred. These rules depend on the movement: some actions use both hands to punch, and the opening bow calls for neither hand to be in hikite. Timing matters too. A hand passing through a low position during a transition may be on its way to an acceptable endpoint. This is why I recorded both quality grades and explicit ``assess now'' or ``wait'' judgments.

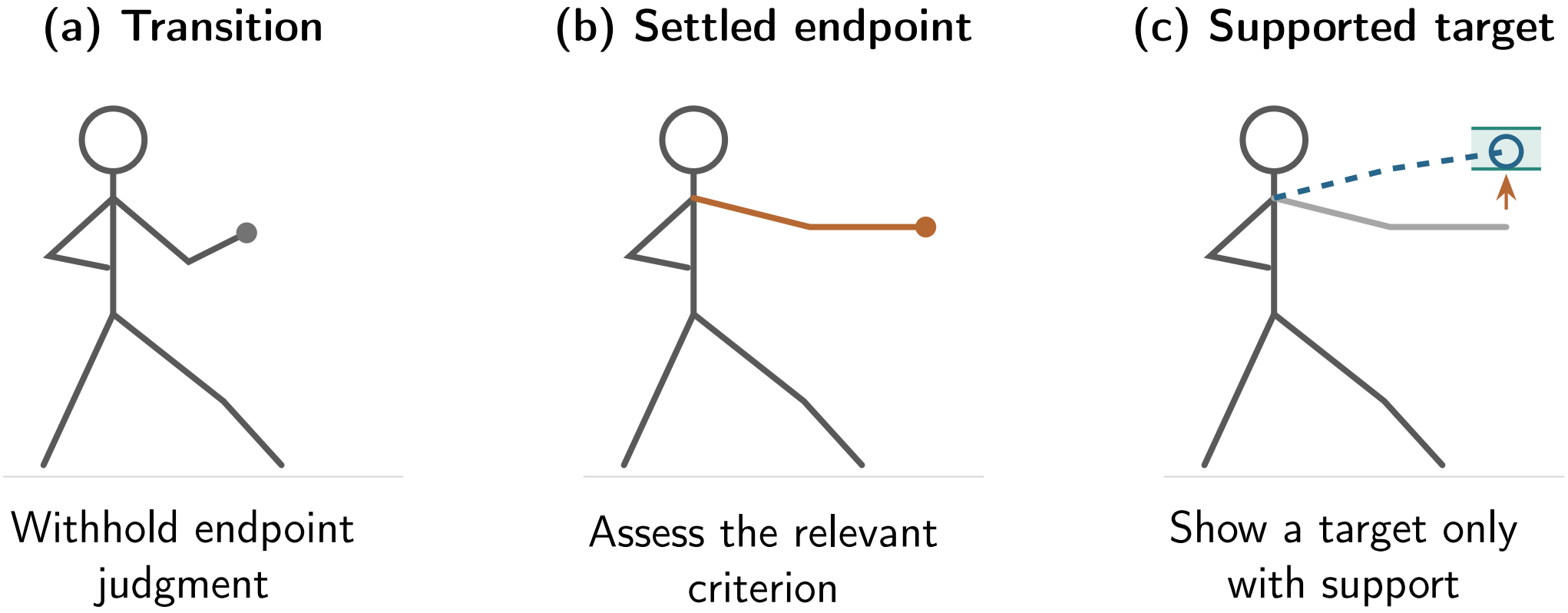
\begin{figure}[htbp]
\centering
\begin{paperdiagram}
\begin{tikzpicture}[x=1cm,y=1cm,font=\sffamily\small,limb/.style={line width=1.5pt,draw=black!65,line cap=round}]
\foreach \x/\title in {0/{(a) Transition},5/{(b) Settled endpoint},10/{(c) Supported target}}{
\begin{scope}[xshift=\x cm]
\node[font=\sffamily\small\bfseries] at (1.8,4.1) {\title};
\draw[limb] (1.2,3.15) circle (.27);
\draw[limb] (1.2,2.88)--(1.2,1.65)--(.6,.35);
\draw[limb] (1.2,1.65)--(2.15,.9)--(2.65,.35);
\draw[limb] (1.2,2.65)--(.65,2.15)--(1.15,2.05);
\draw[black!15] (.25,.25)--(3.7,.25);
\end{scope}}
\draw[limb] (1.2,2.65)--(1.85,2.1)--(2.35,2.35);
\fill[black!55] (2.35,2.35) circle (.09);
\draw[limb,draw=figcolor2] (6.2,2.65)--(7.2,2.4)--(8.2,2.4);
\fill[figcolor2] (8.2,2.4) circle (.09);
\draw[limb,draw=black!35] (11.2,2.65)--(12.2,2.4)--(13.2,2.4);
\fill[figcolor1!15] (12.9,2.9) rectangle (13.5,3.25);
\draw[figcolor1,thick] (12.9,2.9)--(13.5,2.9) (12.9,3.25)--(13.5,3.25);
\draw[dashed,line width=1.4pt,figcolor0] (11.2,2.65)--(12.2,2.9)--(13.2,3.05);
\draw[figcolor0,line width=1.2pt] (13.2,3.05) circle (.13);
\draw[-{Stealth},figcolor2,thick] (13.2,2.55)--(13.2,2.86);
\node[text width=4cm,align=center] at (1.8,-.45) {Withhold endpoint\\judgment};
\node[text width=4cm,align=center] at (6.8,-.45) {Assess the relevant\\criterion};
\node[text width=4cm,align=center] at (11.8,-.45) {Show a target only\\with support};
\end{tikzpicture}
\end{paperdiagram}
\caption{Task schematic: similar hand heights can occur during travel or at completion. The dashed arm and band illustrate the intended feedback.}
\label{fig:task}
\end{figure}

Figure~\ref{fig:task} motivates three research questions. \textbf{RQ1:} How well do trained criterion-specific models identify punch-height and hikite faults under whole-person-held-out development evaluation? \textbf{RQ2:} How do assessment timing, abstention, and the choice of point versus sequence evaluation change the interpretation of those results? \textbf{RQ3:} Do inferred 3D features improve punch-height or stance-depth assessment, and what evidence supports transferring these components into continuous coaching?

\section{Related work}\label{related-work}

Pose estimation makes it possible to measure a learner's movement without collecting a new dataset of joint locations. I use pretrained RTMPose and RTMW models to locate the body and hands, then train smaller models to assess those measurements \cite{rtmpose2023,rtmw2024}. Their emphasis on efficient inference fits the goal of processing video locally as it arrives. SAM 3D Body provides an additional way to estimate body geometry from a single image, which I examine in the offline comparisons \cite{sam3dbody2026}. The practical difficulty is measurement precision: a wrist hidden by a gi sleeve or viewed along the punching arm can move across an assessment threshold because of a keypoint error.

A performance score leaves the learner with much of the work of finding the mistake. Early action-quality assessment methods predict scores for complete performances from pose or video features \cite{pirsiavash2014quality,parmar2017score}. Fitness-AQA moves toward exercise-specific errors \cite{fitnessaqa2022}, while FineDiving shows why the stage of an action matters: it segments and aligns corresponding steps in a learner and exemplar sequence before predicting a score \cite{finediving2022}. That attention to action stages is closely related to the timing problem here. A hand passing below the target during preparation should be treated differently from a completed low punch. My readiness model makes an explicit assess-or-wait decision from the frames available so far, followed by a separate quality judgment.

Useful coaching feedback needs to identify a change the learner can make. ExpertAF combines video and 3D pose to produce expert commentary, retrieve demonstrations and generate corrected pose sequences \cite{expertaf2025}. CoachMe also makes the learner's specific execution central to the feedback by comparing it with a reference motion, including temporal differences, and studies adaptation to skating and boxing with limited data \cite{coachme2025}. Learning Skill-Attributes extends this idea across sports through attributes such as balance and hand positioning \cite{skillattributes2025}. StreamCoach addresses when to intervene directly, using a streaming video-language model trained to remain silent or give coaching as evidence accumulates \cite{streamcoach2026}. With six development participants, I focus on a narrower question: whether small models can identify a particular hand-height fault at an appropriate moment and withhold judgments elsewhere. Pose-correction work by Zhao et al.\ and Hakim's feedback-evaluation framework also make clear why detecting a fault and recommending a correction need separate evaluation \cite{zhao2022feedback,hakim2024feedback}.

Karate-specific work includes both motion generation and camera-based feedback. Richardson and Putze's Motion Diffusion Autoencoders use optical motion-capture recordings to manipulate technique and skill-level attributes while preserving the athlete's anatomy \cite{karatediffusion2025}. Emad et al.'s iKarate uses Kinect skeleton data and Fast Dynamic Time Warping to classify the first seven Heian Shodan movements and a common mistake for each, then reports errors and guidance \cite{ikarate2020}. Silva et al.\ use smartphone pose detection and geometric rules to assess three Shotokan stances from a lateral view, reporting a single-participant feasibility pilot \cite{karatemobile2026}. My study examines fault detection from a single RGB camera during Gekisai Dai Ichi, with an option to withhold judgments and evaluation on participants excluded from fitting.

Selective prediction motivates reporting coverage alongside detections and false warnings, while calibration research cautions against treating model scores as reliable probabilities of correctness \cite{geifman2017selective,guo2017calibration}. Because small-sample cross-validation is uncertain and repeated model selection can bias reported performance \cite{varoquaux2017,cawley2010}, I resample by person and disclose that the headline hikite variant was selected from seven evaluated on the same targets.

\section{Materials and methods}\label{materials-and-methods}

\subsection{Data collection and assessors}\label{data-collection}

The collection contains 30 full recordings from six development participants, whose experience and contributions are summarized in Table~\ref{tab:participants}. P06's fourth attachment duplicated another take and was excluded. P04 takes 05 and 06 were deferred from the recent-label experiments, leaving 28 recordings available for analysis. Each criterion uses only recordings with confirmed grades for that task.

\begin{table}[htbp]
\centering\small
\begin{tabular}{@{}lp{0.55\linewidth}rr@{}}
\toprule
Participant & Reported experience & Takes & Records\\
\midrule
P01 & Fifth dan & 6 & 140\\
P03 & Instructor; third or fourth dan unresolved & 6 & 142\\
P04 & Beginner & 6 & 91\\
P05 & Black belt, six to eight years & 6 & 20\\
P06 & Intermediate & 3 & 12\\
P07 & Beginner & 3 & 10\\
\midrule
Total & & 30 & 415\\
\bottomrule
\end{tabular}
\caption{Development participants. Records are accepted annotations in the initial recent-grade collection, and each may contain several criterion judgments. Two P04 takes were deferred from the recent experiments.}
\label{tab:participants}
\end{table}

Two later participants fall outside this cohort: P08, a brown belt with two to three years of experience, and P09, a different instructor, each supplied three recordings. Their exclusion from the main comparison is explained in Section~\ref{evaluation-and-provenance}.

The recordings were collected informally, with one camera view per take and a mix of landscape and portrait orientations. Camera position and distance were not recorded, making viewpoint a source of variation in the pose measurements. Source frame rates were approximately 30 fps for P03--P07 and approximately 120 fps for P08, while analysis copies were processed at 30 fps. Both intended good and deliberate-error attempts were collected, but intent was not used as a criterion label. The incomplete per-take intent records also limit the interpretation of fault patterns discussed in Section~\ref{hikite-and-stance}.

I am a second-dan Goju-Ryu practitioner and supplied the recent criterion-specific judgments. Participants shown in the paper agreed to public publication of their masked images. Faces are masked, although masks and participant codes cannot guarantee anonymity.

\subsection{Task and annotation units}\label{task-and-annotation-units}

The assessment tasks concern punch height, the height of the returning hand (hikite) and stance depth. Timing judgments determine whether a movement has reached an assessable moment. Table~\ref{tab:task-sets} distinguishes the main evaluation sets from their training labels. Corrections are evaluated separately from fault detection.

Training targets use my confirmed recent criterion grades and exact-frame clarifications. The earlier second reviewer supplied whole-episode judgments, but I changed to frame-level criteria to assess specific faults at specific moments. Automatically suggested grades are excluded unless I confirmed them. Historical agreement and the earlier prospective evaluation are reported in Appendix~\ref{app:dataset-history}. Unknown or hidden anatomy is not treated as acceptable quality. Instructor recordings described as correct throughout are stored separately because they lack individual frame grades. They are excluded from the main experiments.

\begin{figure}[htbp]
\centering
\begin{paperdiagram}
\begin{tikzpicture}[x=1cm,y=1cm,font=\sffamily\footnotesize,
 box/.style={draw=black!40,rounded corners=2pt,text width=3.9cm,minimum height=1.65cm,align=center},
 flow/.style={-{Stealth[length=2mm]},thick,draw=black!60}]
\node[box,fill=figcolor0!6,draw=figcolor0] (source) at (0,0)
 {\textbf{Locate the evidence}\\Person, take, source hash\\Exact frame or interval};
\node[box,fill=figcolor0!6,draw=figcolor0] (review) at (5,0)
 {\textbf{Review one criterion}\\Quality, applicability\\Comment or drawn target};
\node[box,fill=figcolor1!6,draw=figcolor1] (confirm) at (10,0)
 {\textbf{Confirm and version}\\Explicit human judgment\\Preserve earlier revisions};
\draw[flow] (source)--(review);\draw[flow] (review)--(confirm);
\node[box,text width=3.9cm,fill=figcolor1!6,draw=figcolor1] (quality) at (0,-3.3)
 {\textbf{Quality evidence}\\Acceptable or faulty\\for this criterion};
\node[box,text width=3.9cm] (timing) at (5,-3.3)
 {\textbf{Applicability evidence}\\Transition / not visible\\Retain explicit status};
\node[box,text width=3.9cm,fill=figcolor2!6,draw=figcolor2] (target) at (10,-3.3)
 {\textbf{Correction evidence}\\Direction or target range\\Separate validation};
\draw[flow] (confirm.south)--(10,-1.65)--(0,-1.65)--(quality.north);
\draw[flow] (5,-1.65)--(timing.north);
\draw[flow] (10,-1.65)--(target.north);
\end{tikzpicture}
\end{paperdiagram}
\caption{Review produces separate quality, applicability and correction targets. Only confirmed human judgments enter training.}
\label{fig:annotation-flow}
\end{figure}
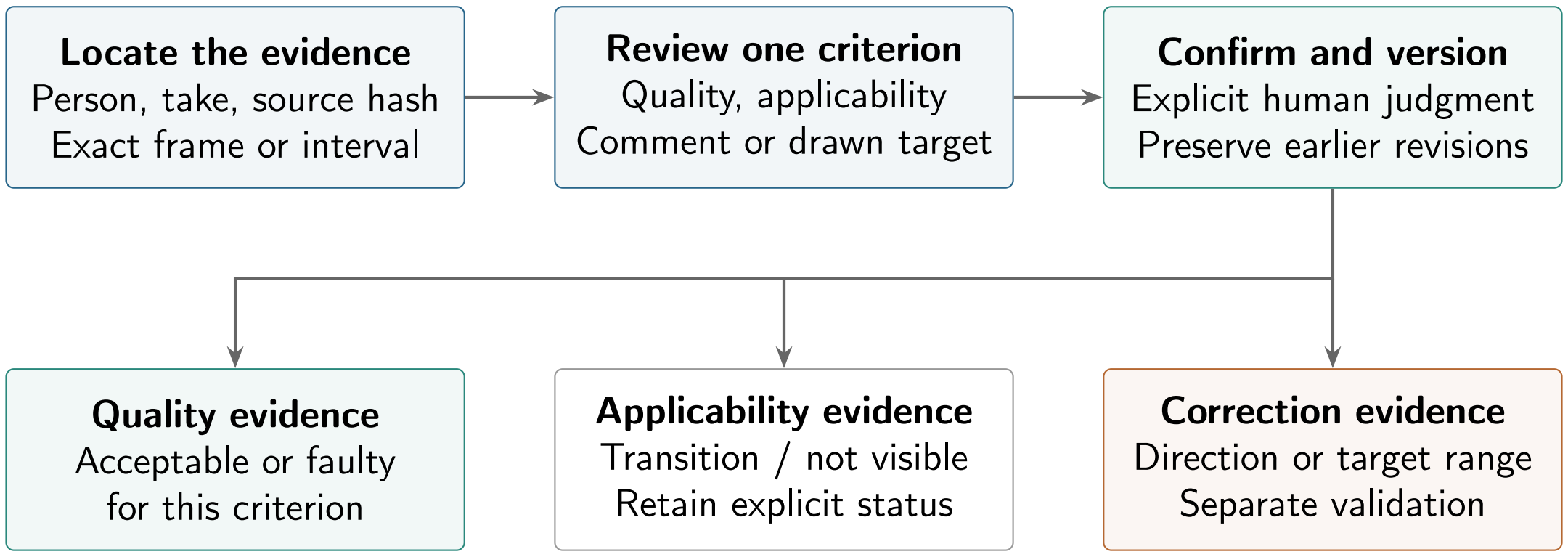

The initial recent-grade collection contains 415 accepted annotation records (Table~\ref{tab:participants}). A record may contain several criterion judgments, so record counts differ from the number of targets in each experiment. Another 69 annotations inherit whole-recording judgments and are excluded by default. Later exact-frame clarifications form separate label sets, and Figure~\ref{fig:annotation-flow} shows how confirmed annotations enter the tasks.

\begin{table}[htbp]
\centering\small
\begin{tabular}{@{}p{0.20\linewidth}p{0.73\linewidth}@{}}
\toprule
Task & Main evaluation set\\
\midrule
Punch height & 117 frames (44 faulty, 73 acceptable), grouped into 52 units: 46 points and six sequences (24 faulty, 28 acceptable). All four heads use the same pool of 52 training point labels.\\[3pt]
Low hikite & 70 known targets (13 low, 57 acceptable); six unknown judgments excluded.\\[3pt]
Punch timing & 647 distinct source-frame judgments: 171 assessable, 475 outside the assessable moment and one unknown.\\[3pt]
Stance depth & 338 judged endpoints (13 faulty, 325 acceptable), plus one unresolved endpoint.\\
\bottomrule
\end{tabular}
\caption{Task-specific evaluation units. These sets overlap and cannot be added to obtain a dataset size. The punch training pool and the reviewed units are separate counts. Earlier experiments use different label sets (Appendix~\ref{app:dataset-history}).}
\label{tab:task-sets}
\end{table}

\subsection{Participant-level visual evidence}
\begin{figure}[htbp]\centering
\includegraphics[width=.98\linewidth]{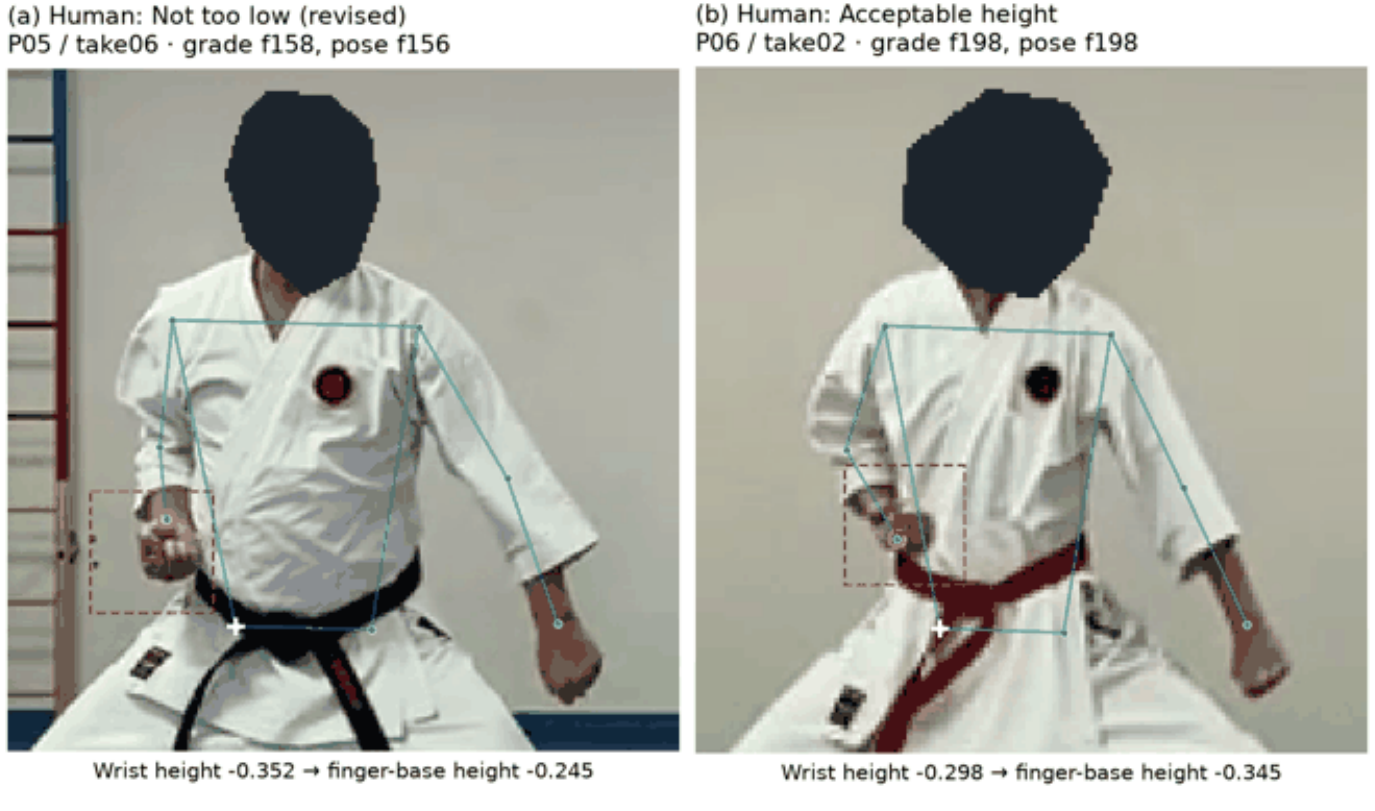}
\caption{Recorded participants with pose measurements. Cyan: upper body; yellow: wrists; magenta: finger-base midpoints; white: same-side hips. Dashed boxes highlight the hands. Height is hand-minus-hip displacement divided by torso length. Panel (a)'s pose sample precedes the original grade by two frames (0.067 s); panel (b) is aligned. Appendix~\ref{app:height-reconciliation} records my corrections to earlier low-height grades for (a) and the P03 example in Figure~\ref{fig:participant-mesh}.}
\label{fig:participant-landmarks}
\end{figure}

Figures~\ref{fig:participant-landmarks} and~\ref{fig:participant-mesh} show selected participants and saved pose estimates. The figure images have opaque face masks. The original recordings are unchanged.


\subsection{Evaluation and provenance}\label{evaluation-and-provenance}

The fitted-model experiments use six whole-person folds, excluding each held person's data and source hashes from training (Figure~\ref{fig:person-split}). Scaling and visual-fusion PCA are fitted within the training fold. P08 remains excluded to preserve its earlier prospective evaluation. P09 was described as correct throughout each recording, but has no separately graded frames. Those references are excluded by default.

Repeated error inspection guided annotation, so the held-person results remain development evidence. I report fault detection, false warnings and coverage separately, and never count abstentions as correct. For punch sequences, any warning on a graded frame counts as a warned unit; a unit is withheld only when none of its graded frames receives an assessment. Timing is scored independently: either acceptance or a warning outside an assessable moment is a timing error. Each distinct source-frame timing judgment is counted once, although several can belong to the same movement.

\subsection{Pose measurements and movement context}\label{pose-measurements-and-movement-context}

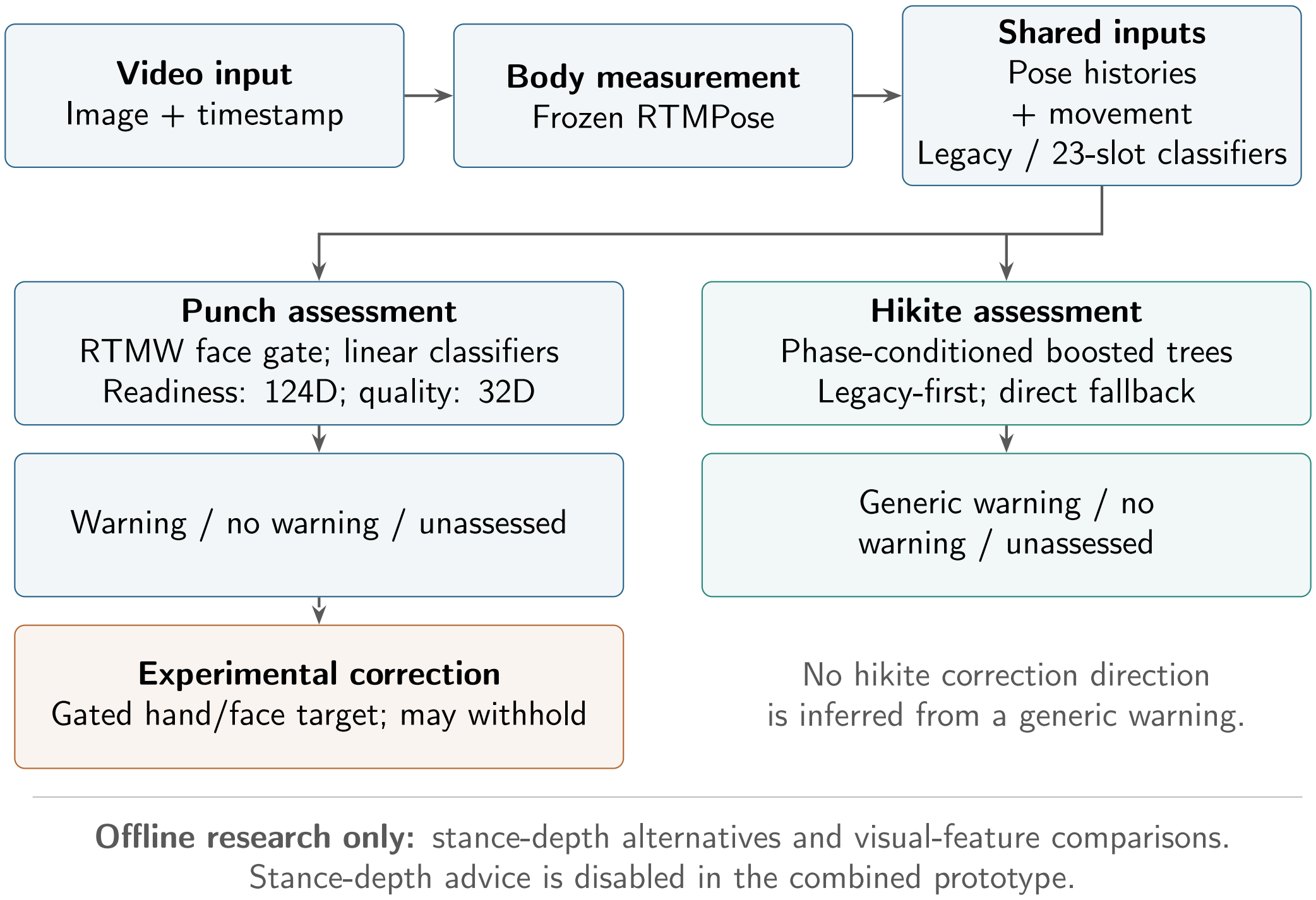
\begin{figure}[htbp]
\centering
\begin{paperdiagram}
\begin{tikzpicture}[x=1cm,y=1cm,font=\sffamily\footnotesize,
 box/.style={draw=figcolor0,fill=figcolor0!6,rounded corners=3pt,text width=3.9cm,align=center,minimum height=1.5cm},
 flow/.style={-{Stealth[length=2mm]},thick,draw=black!65}]
\node[box] (input) at (0,0) {\textbf{Video input}\\Image + timestamp};
\node[box] (pose) at (4.7,0) {\textbf{Body measurement}\\Frozen RTMPose};
\node[box] (context) at (9.4,0) {\textbf{Shared inputs}\\Pose histories + movement\\Legacy / 23-slot classifiers};
\draw[flow] (input)--(pose);\draw[flow] (pose)--(context);
\node[box,text width=6.1cm] (punch) at (1.2,-2.7) {\textbf{Punch assessment}\\RTMW face gate; linear classifiers\\Readiness: 124D; quality: 32D};
\node[box,text width=6.1cm,draw=figcolor1,fill=figcolor1!6] (hikite) at (8.4,-2.7) {\textbf{Hikite assessment}\\Phase-conditioned boosted trees\\Legacy-first; direct fallback};
\draw[flow] (context.south)--(9.4,-1.45)--(1.2,-1.45)--(punch.north);
\draw[flow] (8.4,-1.45)--(hikite.north);
\node[box,text width=6.1cm] (pout) at (1.2,-4.5) {Warning / no warning / unassessed};
\node[box,text width=6.1cm,draw=figcolor1,fill=figcolor1!6] (hout) at (8.4,-4.5) {Generic warning / no warning / unassessed};
\draw[flow] (punch)--(pout);\draw[flow] (hikite)--(hout);
\node[box,text width=6.1cm,draw=figcolor2,fill=figcolor2!7,minimum height=1.5cm] (target) at (1.2,-6.3) {\textbf{Experimental correction}\\Gated hand/face target; may withhold};
\draw[flow,dashed] (pout)--(target);
\node[text width=6.1cm,align=center,text=black!65] at (8.4,-6.3) {No hikite correction direction\\is inferred from a generic warning.};
\draw[black!25] (-1.8,-7.35)--(11.5,-7.35);
\node[text width=13cm,align=center,text=black!65] at (4.8,-8) {\textbf{Offline research only:} stance-depth alternatives and visual-feature comparisons.\\Stance-depth advice is disabled in the combined prototype.};
\end{tikzpicture}
\end{paperdiagram}
\caption{Prototype architecture. RTMPose supplies body histories; conditional RTMW supplies punch visibility. D denotes feature dimensions. Dashed correction paths are experimental; arrows show dependencies.}
\label{fig:pipeline}
\end{figure}

The pipeline uses pretrained RTMPose/RTMW networks for visual measurements and project-trained models for assessment (Figure~\ref{fig:pipeline})~\cite{rtmpose2023,rtmw2024}.

The causal runtime processes images in order at 30fps and retains a bounded history. Every third frame updates the tracked body crop, and intervening frames use the current crop. Downstream features use only observations available at the current time.

Hand height has different meanings during a punch, a return to hikite and a transition, so assessment needs an estimate of movement context. The runtime combines mapped legacy labels with a direct classifier over 23 reviewed positions, trained on 408 causal calibration histories with 290 features. These estimates provide approximate context; agreement with reviewed positions is evaluated separately from fault detection.

\subsection{Punch quality, readiness, and hikite}\label{punch-quality-readiness-and-hikite}

The punch pose model measures wrist height, extension, elbow angle, shoulder geometry and short histories, normalized by hip midpoint and shoulder-to-hip scale (Figure~\ref{fig:geometry}). The main comparison tests whether these 32 features improve on wrist height alone. A separate experiment adds pretrained JEPA representations with training-only PCA16; the evaluated replay uses pose alone.

A separate readiness model determines whether the current punch moment is assessable. Its 124 inputs extend a 52-feature temporal representation with signed and absolute changes in relative shoulder, hip, elbow, and wrist vectors. The recent temporal measurements correspond to frame offsets \ensuremath{-}9, \ensuremath{-}6, \ensuremath{-}3, and 0. The three-state model uses two affine outside-state scores and a fixed reference score for the assessable state. The states are before, assessable and after. An unspecified outside label teaches that assessment should wait without assigning a before/after subtype. Missing required observations cause assessment to be withheld, as illustrated in Figure~\ref{fig:history-gate}.

The low-hikite model estimates whether the returning hand is too low, using movement context to select that hand. Because the movement classifier can be uncertain, the same quality model scores 23 possible contexts. A mapping learned from training data assigns movement probabilities to these contexts. Each fault score above 0.5 votes for a low hand, and the movement weights supporting warning or no warning must sum to at least 0.5 for an assessment. Otherwise the model abstains, with unmapped probability left unknown. These weighted votes are not calibrated fault probabilities.

The quality model uses histogram gradient boosting on 24 inputs. Six measurements---hand-to-hip vertical and horizontal displacement, elbow angle, reach, shoulder width and torso lean---each contribute an endpoint, median, standard deviation and endpoint-minus-first summary over four causal samples. The hand landmark is the midpoint of two finger bases. Each held-person fold uses training-only scaling and class/person-balanced weights. Hyperparameters are listed in Appendix~\ref{reproducibility-and-author-verification}. The earlier generic-hikite replay uses a different head and is reported separately.

\subsection{Main comparison recipes and cohort relationships}\label{main-comparison-recipes-and-cohort-relationships}

The main punch comparison uses the same pool of 52 point labels for all four heads (Table~\ref{tab:punch-inputs}). The 2D-only ablation was added post hoc to isolate the contribution of the SAM3D coordinate. All three logistic heads use $C=0.1$, threshold 0.5, class/person-balanced loss weights and training-only standardization. Evaluation counts are unweighted.

\begin{table}[htbp]
\centering\small
\begin{tabular}{@{}p{0.22\linewidth}p{0.71\linewidth}@{}}
\toprule
Head & Inputs\\
\midrule
Pose reference & 32 geometric and short-history features.\\[3pt]
2D/3D & Two image-plane wrist-height coordinates and one SAM3D hand-root/nose coordinate projected along the torso.\\[3pt]
2D-only & The same two image-plane wrist-height coordinates, without the SAM3D coordinate.\\[3pt]
Wrist-height cutoff & One torso-normalized wrist-height feature, with a separate cutoff for each measured arm.\\
\bottomrule
\end{tabular}
\caption{Punch heads compared on shared labels and with the same readiness gate.}
\label{tab:punch-inputs}
\end{table}

For each arm, the cutoff is the midpoint between the highest acceptable and lowest faulty training values. All twelve arm-specific training strata have positive gaps and at least two people per class. Six folds exclude each evaluated person and their recordings. The comparison reuses the existing 52-label pose and 2D/3D fits and fits the 2D-only models and cutoffs to those same labels. All four heads share the readiness gate without retraining it. Duration weighting and other comparisons appear in Appendix~\ref{app:additional-comparisons}.

The historical stance comparison applies the same boosted-tree recipe to current2D, SAM projected2D and SAM inferred3D features, using train-only preprocessing, a fixed seed and threshold 0.5. The later compact constrained SAM models use revised labels and form a separate comparison.

\subsection{Correction display and runtime scope}\label{correction-display-and-runtime-scope}

\begin{figure}[htbp]
\centering
\begin{paperdiagram}
\begin{tikzpicture}[x=1cm,y=1cm,font=\sffamily\small,
 flow/.style={-{Stealth[length=2mm]},thick},
 limb/.style={draw=black!45,line width=1.5pt,line cap=round}]
\node[anchor=west,font=\sffamily\small\bfseries] at (0,4.65) {(a) Image-plane construction};
\draw[black!35,thick] (2,3.45) ellipse (.48 and .72);
\draw[limb] (1.8,2.75)--(1.6,2.35)--(1.6,.8);
\draw[limb] (1.6,2.35)--(3.05,1.9)--(4.5,1.9);
\fill[figcolor0] (2,3.65) circle (.065);
\fill[figcolor0] (2,2.85) circle (.065);
\draw[black!30,dotted] (.6,3.65)--(2,3.65) (.6,2.85)--(2,2.85);
\draw[{Stealth}-{Stealth},figcolor0] (.8,2.85)--(.8,3.65);
\node[anchor=east] at (.65,3.25) {$s_f$};
\node[anchor=west,font=\sffamily\footnotesize] at (2.65,3.95) {Eye center $e$};
\draw[black!40] (2.1,3.65)--(2.55,3.95);
\node[anchor=west,font=\sffamily\footnotesize] at (2.65,2.8) {Chin $c$};
\draw[black!40] (2.1,2.85)--(2.55,2.8);
\fill[figcolor2] (4.5,1.9) circle (.1);
\draw[figcolor0,thick] (4.5,3.55) circle (.13);
\draw[figcolor0,dashed] (4.5,2.1)--(4.5,3.35);
\draw[flow,figcolor0] (4.5,2.95)--(4.5,3.35);
\node[anchor=east,font=\sffamily\footnotesize] at (4.35,1.25) {Measured fist $f$};
\draw[black!40] (4.4,1.8)--(4.15,1.45);
\node[anchor=west,font=\sffamily\footnotesize] at (4.8,3.55) {$f^*$};
\draw[flow,black!55] (5.6,2.7)--(5.6,1.7);
\node[anchor=west,font=\sffamily\footnotesize] at (5.75,2.2) {$+y$};
\node[anchor=west,font=\sffamily\small\bfseries] at (7,4.65) {(b) Vertical target only};
\node[anchor=west] at (7,3.8) {$s_f=\lVert c-e\rVert_2$};
\node[anchor=west] at (7,3.1) {$x^*=f_x$};
\node[anchor=west] at (7,2.4) {$y^*=c_y+\alpha s_f$};
\node[anchor=west,font=\sffamily\footnotesize] at (7,1.7)
 {$\alpha$: fitted target offset};
\node[anchor=west,font=\sffamily\footnotesize] at (7,.9)
 {Open circle: proposed fist height};
\node[anchor=west,font=\sffamily\footnotesize] at (7,.3)
 {Filled circle: measured fist proxy};
\node[anchor=west,text width=6.3cm,align=left,font=\sffamily\footnotesize,text=black!70] at (7,-.65)
 {No horizontal correction,\\limb reconstruction, or\\validated acceptable band.};
\end{tikzpicture}
\end{paperdiagram}
\caption{Experimental correction geometry. Face scale normalizes the chin offset; the fist proxy is the coordinate-wise median of 20 finger landmarks.}
\label{fig:correction-geometry}
\end{figure}
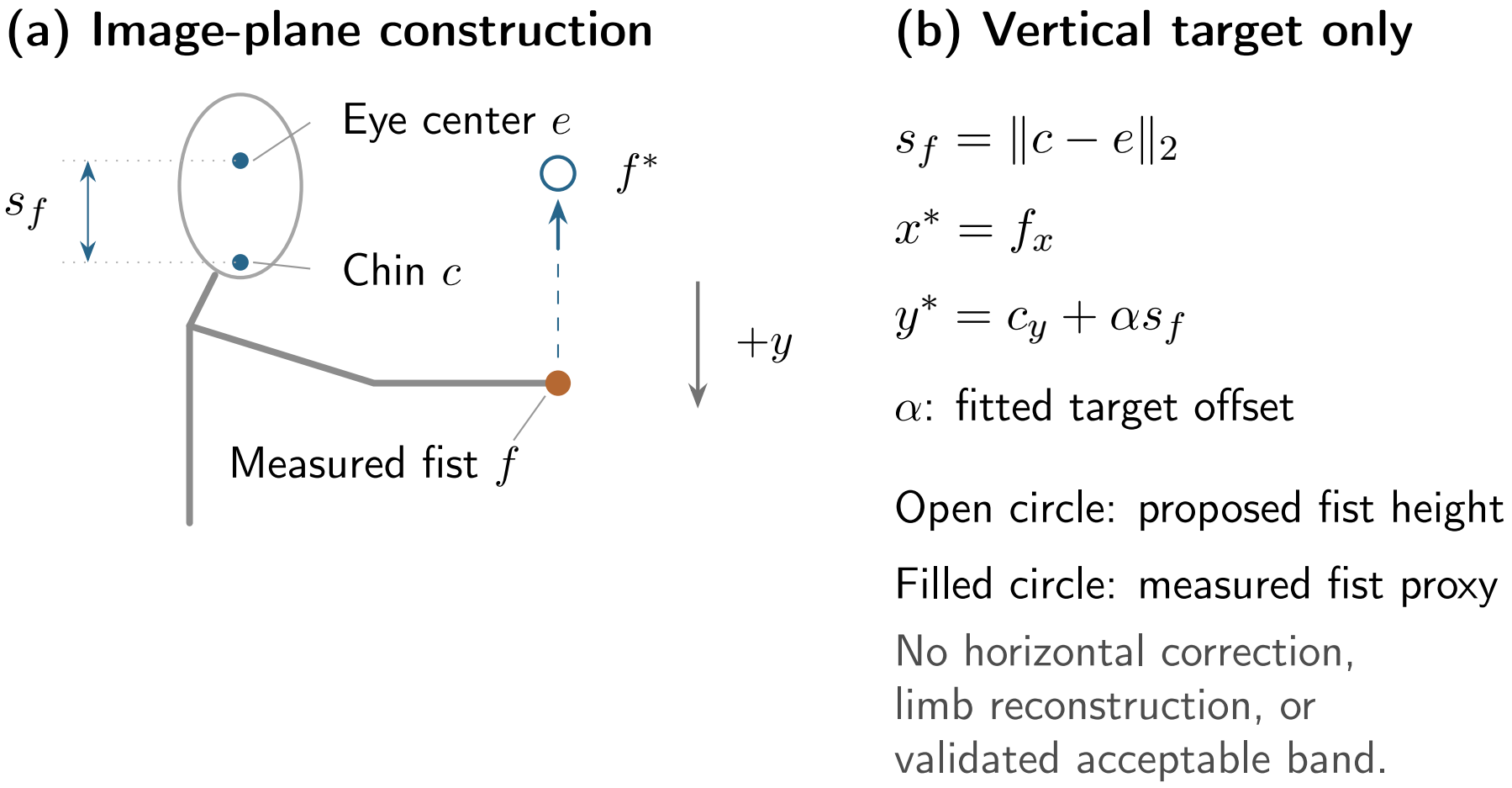

The correction wrapper attaches exact-frame RTMW hand/face geometry to qualifying punch warnings. Two candidate target heights were tested, but the acceptable interval between or around them remains unvalidated. Figure~\ref{fig:correction-geometry} shows how the overlay changes the vertical position while preserving the measured horizontal coordinate.

A local camera adapter maps captures to nominal 30 Hz slots, preserves missing observations, and rejects stale or mismatched overlays. The nine-slot gap reset and 200 ms display-age limit are engineering policies. Browser playback has lower punch coverage than offline replay. For the evaluated replay, each participant is assessed by models trained without that person. Appendix~\ref{app:inference-candidate} describes a later camera model trained on all six development participants.

\section{Results}\label{results}

The results first compare punch quality heads and then examine when assessment occurs. Hikite and stance use their own criterion-specific targets.

\subsection{Punch height}\label{punch-height}

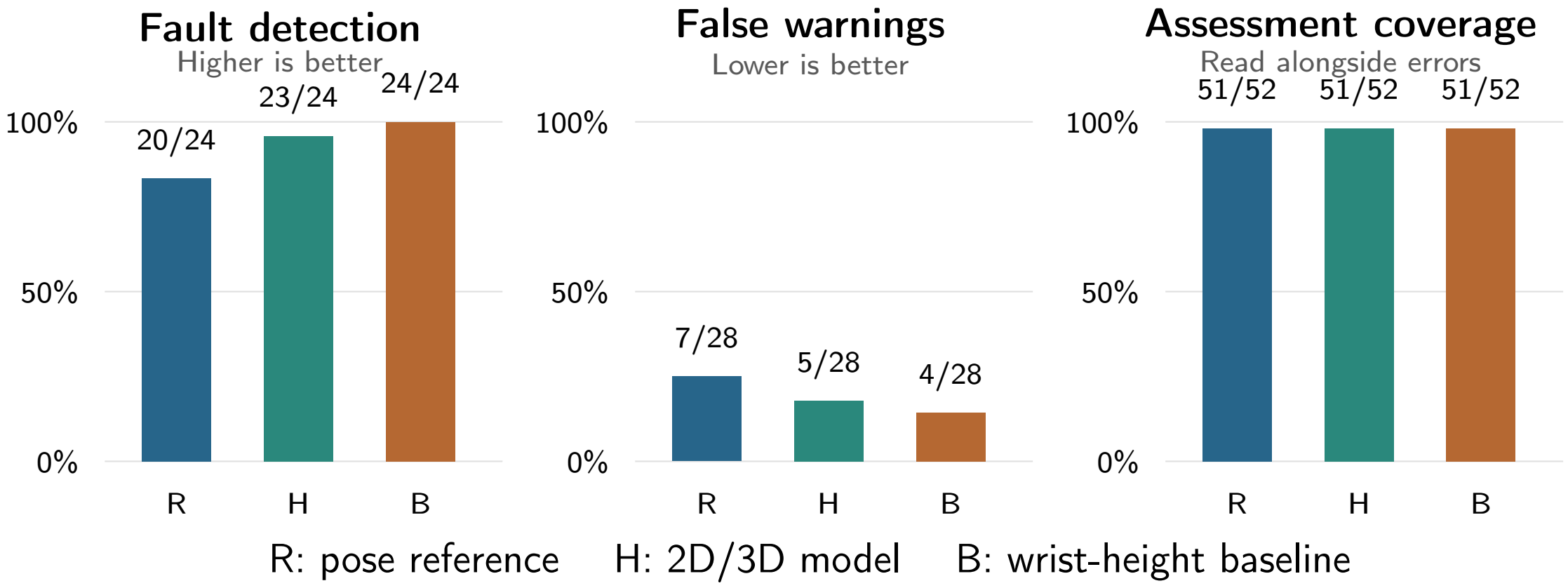
\begin{figure}[htbp]\centering\begin{paperdiagram}
\begin{tikzpicture}[x=1cm,y=1cm,font=\sffamily\scriptsize]
\begin{scope}[xshift=0cm]
\node[font=\sffamily\small\bfseries] at (2,4.1) {Fault detection};
\node[text=black!65] at (2,3.75) {Higher is better};
\draw[black!12] (.35,0) -- (4.1,0);\node[anchor=east] at (.25,0) {0\%};
\draw[black!12] (.35,1.6) -- (4.1,1.6);\node[anchor=east] at (.25,1.6) {50\%};
\draw[black!12] (.35,3.2) -- (4.1,3.2);\node[anchor=east] at (.25,3.2) {100\%};
\fill[figcolor0] (0.700,0) rectangle (1.350,2.666667);
\node[anchor=south] at (1.025,2.726667) {20/24};
\node[anchor=north] at (1.025,-.15) {R};
\fill[figcolor1] (1.850,0) rectangle (2.500,3.066667);
\node[anchor=south] at (2.175,3.126667) {23/24};
\node[anchor=north] at (2.175,-.15) {H};
\fill[figcolor2] (3.000,0) rectangle (3.650,3.200000);
\node[anchor=south] at (3.325,3.260000) {24/24};
\node[anchor=north] at (3.325,-.15) {B};
\end{scope}
\begin{scope}[xshift=5cm]
\node[font=\sffamily\small\bfseries] at (2,4.1) {False warnings};
\node[text=black!65] at (2,3.75) {Lower is better};
\draw[black!12] (.35,0) -- (4.1,0);\node[anchor=east] at (.25,0) {0\%};
\draw[black!12] (.35,1.6) -- (4.1,1.6);\node[anchor=east] at (.25,1.6) {50\%};
\draw[black!12] (.35,3.2) -- (4.1,3.2);\node[anchor=east] at (.25,3.2) {100\%};
\fill[figcolor0] (0.700,0) rectangle (1.350,0.800000);
\node[anchor=south] at (1.025,0.860000) {7/28};
\node[anchor=north] at (1.025,-.15) {R};
\fill[figcolor1] (1.850,0) rectangle (2.500,0.571429);
\node[anchor=south] at (2.175,0.631429) {5/28};
\node[anchor=north] at (2.175,-.15) {H};
\fill[figcolor2] (3.000,0) rectangle (3.650,0.457143);
\node[anchor=south] at (3.325,0.517143) {4/28};
\node[anchor=north] at (3.325,-.15) {B};
\end{scope}
\begin{scope}[xshift=10cm]
\node[font=\sffamily\small\bfseries] at (2,4.1) {Assessment coverage};
\node[text=black!65] at (2,3.75) {Read alongside errors};
\draw[black!12] (.35,0) -- (4.1,0);\node[anchor=east] at (.25,0) {0\%};
\draw[black!12] (.35,1.6) -- (4.1,1.6);\node[anchor=east] at (.25,1.6) {50\%};
\draw[black!12] (.35,3.2) -- (4.1,3.2);\node[anchor=east] at (.25,3.2) {100\%};
\fill[figcolor0] (0.700,0) rectangle (1.350,3.138462);
\node[anchor=south] at (1.025,3.198462) {51/52};
\node[anchor=north] at (1.025,-.15) {R};
\fill[figcolor1] (1.850,0) rectangle (2.500,3.138462);
\node[anchor=south] at (2.175,3.198462) {51/52};
\node[anchor=north] at (2.175,-.15) {H};
\fill[figcolor2] (3.000,0) rectangle (3.650,3.138462);
\node[anchor=south] at (3.325,3.198462) {51/52};
\node[anchor=north] at (3.325,-.15) {B};
\end{scope}
\node[font=\sffamily\small,align=center,text width=14cm] at (7,-.95) {R: pose reference \quad H: 2D/3D model \quad B: wrist-height baseline};
\end{tikzpicture}\end{paperdiagram}
\caption{Punch outcomes on the shared 52-label training set and 52 reviewed units, with the same gate for the three original heads. The 2D-only ablation has identical gated unit outcomes to H; Table~\ref{tab:punch-shared} includes its distinct frame-level outcomes.}
\label{fig:punch}
\end{figure}

Table~\ref{tab:punch-shared} and Figure~\ref{fig:punch} show the punch comparison on 117 graded frames grouped into 52 reviewed units. The 24 faulty units split across P01/P03/P04/P05/P06/P07 as 9/2/1/9/1/2 and come from 15 recordings; P01 and P05 contribute 18 of the 24. I kept the original labels for this comparison and report later corrections separately.

\begin{table}[htbp]
\centering\scriptsize
\setlength{\tabcolsep}{4pt}
\begin{tabular}{lrrrrrr}\toprule
 & \multicolumn{3}{c}{Reviewed units} & \multicolumn{3}{c}{Individual frames} \\
Head / gate & \shortstack{Faults\\detected /24} & \shortstack{False\\warnings /28} & \shortstack{Correct /\\assessed} & \shortstack{Faults\\detected /44} & \shortstack{False\\warnings /73} & \shortstack{Correct /\\assessed} \\ \midrule
Pose reference, raw & 20 & 9 & 39/52 & 40 & 15 & 98/117 \\
2D/3D, raw & 23 & 5 & 46/52 & 43 & 10 & 106/117 \\
2D-only, raw & 23 & 6 & 45/52 & 43 & 16 & 100/117 \\
Wrist cutoff, raw & 24 & 4 & 48/52 & 44 & 18 & 99/117 \\
\midrule
Pose reference, gated & 20 & 7 & 40/51 & 40 & 12 & 98/114 \\
2D/3D, gated & 23 & 5 & 45/51 & 43 & 9 & 104/114 \\
2D-only, gated & 23 & 5 & 45/51 & 43 & 14 & 99/114 \\
Wrist cutoff, gated & 24 & 4 & 47/51 & 44 & 16 & 98/114 \\
\midrule
Always acceptable, gated & 0 & 0 & 27/51 & 0 & 0 & 70/114 \\
Always fault, gated & 24 & 27 & 24/51 & 44 & 70 & 44/114 \\
\bottomrule\end{tabular}
\caption{Comparison using the same 52 training labels. Raw coverage: 52/52 units, 117/117 frames. Gated coverage: 51/52 units, 114/117 frames; only acceptable observations are withheld. A brief warning counts once per reviewed sequence.}
\label{tab:punch-shared}
\end{table}

The cutoff gives the highest gated unit accuracy, while 2D/3D produces fewer false-warning frames. The cutoff scores 47/51 (92.16\%), compared with 45/51 (88.24\%) for 2D/3D and 40/51 (78.43\%) for the pose reference. On assessed frames, 2D/3D scores 104/114 (91.23\%), compared with 98/114 (85.96\%) for both the pose reference and cutoff. The cutoff catches the remaining fault but adds seven false-warning frames relative to 2D/3D. In one acceptable 13-frame P01 sequence, it warns on ten frames, whereas the pose reference and 2D/3D each warn on four. All three still incur one false-warning unit for that sequence, which explains why frame and unit results differ.

The 2D-only ablation makes exactly the same gated unit decisions as 2D/3D: 45/51 correct, with 23/24 faults detected and five false-warning units. Adding the 3D coordinate removes five false-warning frames (14 to 9) without changing fault decisions (43/44 detected). Four changed frames belong to an acceptable P01 sequence and one to an acceptable P06 sequence. Wrist height thus carries most of the observed signal: the 32-feature pose model performs worse, and the 3D gain is confined to frames within two acceptable sequences.

Under two later label corrections, the unchanged cutoff and 2D/3D predictions each detect 45/46 fault frames, while false warnings remain higher for the cutoff (15 versus 7). Appendix~\ref{app:additional-comparisons} gives the separate sensitivity analysis.

Against the pose reference, 2D/3D corrects five unit errors and introduces none (exact McNemar $p=0.0625$). The cutoff corrects three 2D/3D errors and introduces one ($p=0.625$), with its net two-unit advantage coming from P07. Neither paired test establishes a unit-level difference. A descriptive whole-person bootstrap gives a $+1.82$ to $+20.00$ percentage-point interval for 2D/3D versus pose. These analyses use different assumptions: McNemar treats units as independent, whereas the bootstrap resamples six people with predictions held fixed. Neither accounts for adaptive model and annotation choices or establishes equivalence. The older 41-versus-52-label comparison is in Appendix~\ref{app:additional-comparisons}.

The constant-policy controls show that the quality heads contribute information beyond the shared readiness gate. Always accepting and always warning score 27/51 and 24/51 with the gate, below every quality head; ungated always-acceptable scores 28/52 (53.85\%). The gate withholds just three acceptable frames in this quality set. A separate timing audit tests whether assessment opens at appropriate moments.

In the timing audit, the gate assesses 157 of 171 assessable samples and withholds 14. It also assesses 20 of 475 outside samples, withholding the other 455. Most of these premature or late assessments are warnings (18 warnings and two acceptances), so timing errors can create unnecessary feedback even when the quality head recognizes the hand position correctly. The one timing-unknown sample is withheld.

\subsection{Hikite and stance}\label{hikite-and-stance}

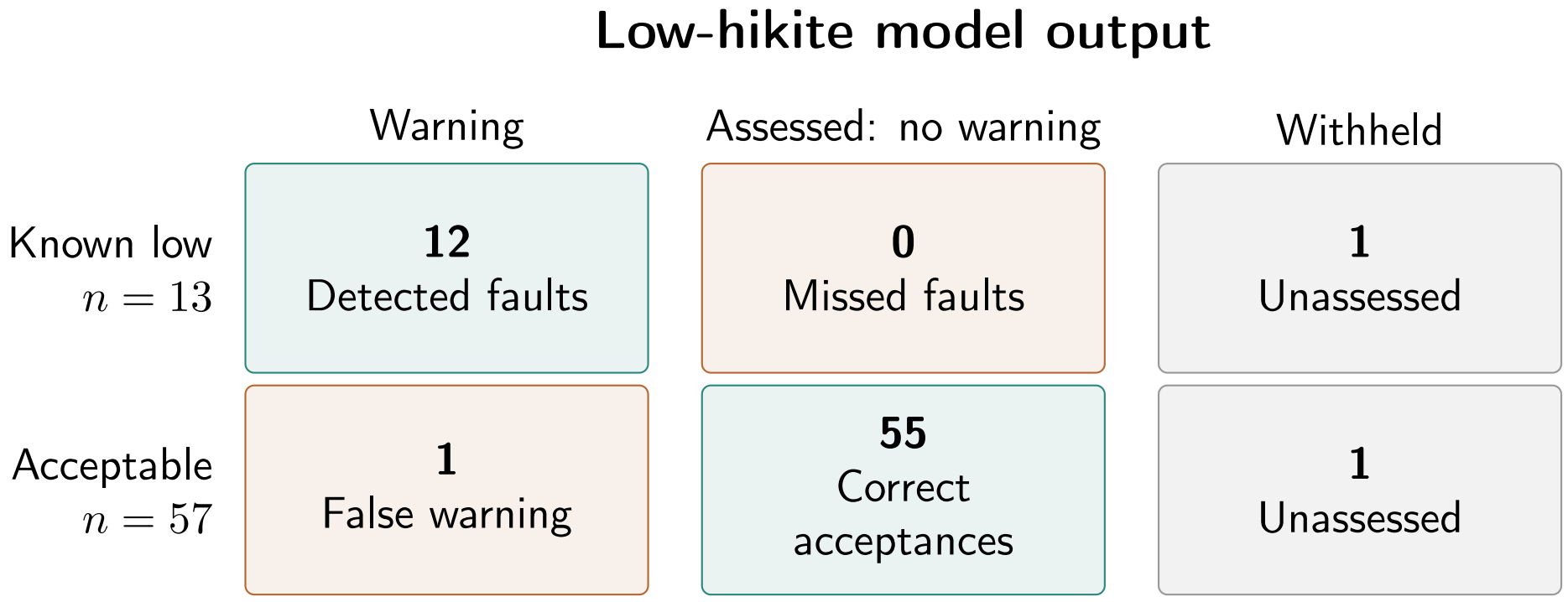
\begin{figure}[htbp]
\centering
\begin{paperdiagram}
\begin{tikzpicture}[x=1cm,y=1cm,font=\sffamily\footnotesize,
 cell/.style={rounded corners=2pt,text width=2.9cm,minimum width=3.1cm,minimum height=1.65cm,align=center}]
\node[font=\sffamily\bfseries] at (6.5,2.2) {Low-hikite model output};
\node at (2.9,1.45) {Warning};
\node at (6.5,1.45) {Assessed: no warning};
\node at (10.1,1.45) {Withheld};
\node[anchor=east,align=right] at (1.2,.35) {Known low\\$n=13$};
\node[anchor=east,align=right] at (1.2,-1.4) {Acceptable\\$n=57$};
\node[cell,draw=figcolor1,fill=figcolor1!10] at (2.9,.35)
 {\textbf{12}\\Detected faults};
\node[cell,draw=figcolor2,fill=figcolor2!10] at (6.5,.35)
 {\textbf{0}\\Missed faults};
\node[cell,draw=black!40,fill=black!5] at (10.1,.35)
 {\textbf{1}\\Unassessed};
\node[cell,draw=figcolor2,fill=figcolor2!10] at (2.9,-1.4)
 {\textbf{1}\\False warning};
\node[cell,draw=figcolor1,fill=figcolor1!10] at (6.5,-1.4)
 {\textbf{55}\\Correct\\acceptances};
\node[cell,draw=black!40,fill=black!5] at (10.1,-1.4)
 {\textbf{1}\\Unassessed};
\end{tikzpicture}
\end{paperdiagram}
\caption{Low-hikite outcomes with revised labels on 13 low-hand and 57 acceptable targets. Two judgments are withheld; six unknown targets are excluded.}
\label{fig:hikite-outcomes}
\end{figure}

The low-hikite model detects 12/13 low hands and gives one false warning among 57 acceptable targets, but I selected it from seven variants evaluated on these same 70 known targets (Table~\ref{tab:height-reconciliation}). With conditional voting and probabilistic context mapping, the model correctly accepts 55 targets and withholds one fault and one acceptable target, giving coverage of 68/70. Six unknown judgments are excluded. Figure~\ref{fig:hikite-outcomes} shows these outcomes; the earlier generic-hikite audit and all seven variants appear in Appendix~\ref{app:height-reconciliation}.

The thirteen faults come from only two recordings and two people. Nine are from P01 take04, historically designated for hikite errors, and four are from P05 take05, whose per-take intent is unknown. The number of independently recorded faulty performances is therefore much smaller than the target count.

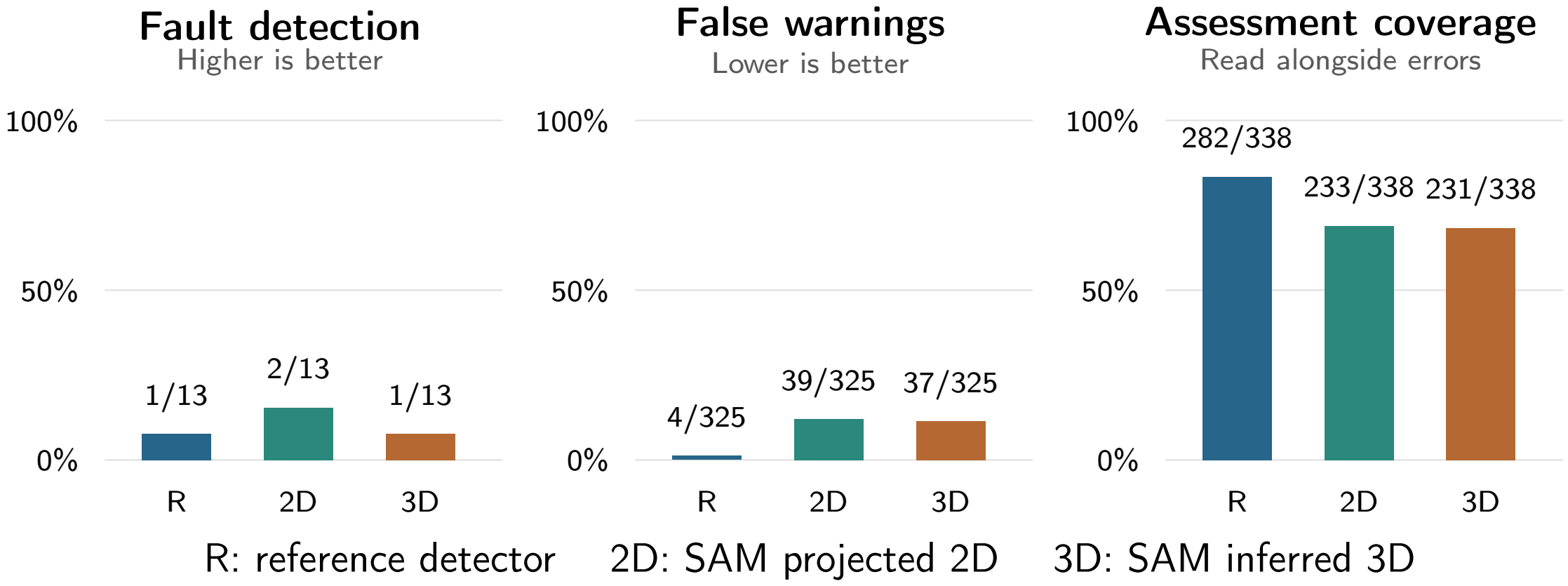
\begin{figure}[htbp]
\centering
\begin{paperdiagram}
\begin{tikzpicture}[x=1cm,y=1cm,font=\sffamily\scriptsize]
\begin{scope}[xshift=0.0cm]
\node[font=\sffamily\small\bfseries] at (2,4.1) {Fault detection};
\node[font=\sffamily\scriptsize,text=black!65] at (2,3.75) {Higher is better};
\draw[black!12] (0.35,0.0) -- (4.1,0.0);
\node[anchor=east] at (0.25,0.0) {0\%};
\draw[black!12] (0.35,1.6) -- (4.1,1.6);
\node[anchor=east] at (0.25,1.6) {50\%};
\draw[black!12] (0.35,3.2) -- (4.1,3.2);
\node[anchor=east] at (0.25,3.2) {100\%};
\fill[figcolor0] (0.7,0) rectangle (1.35,0.24615384615384617);
\node[anchor=south] at (1.025,0.30615384615384617) {1/13};
\node[anchor=north] at (1.025,-.15) {R};
\fill[figcolor1] (1.8499999999999999,0) rectangle (2.5,0.49230769230769234);
\node[anchor=south] at (2.175,0.5523076923076924) {2/13};
\node[anchor=north] at (2.175,-.15) {2D};
\fill[figcolor2] (3.0,0) rectangle (3.65,0.24615384615384617);
\node[anchor=south] at (3.325,0.30615384615384617) {1/13};
\node[anchor=north] at (3.325,-.15) {3D};
\end{scope}
\begin{scope}[xshift=5.0cm]
\node[font=\sffamily\small\bfseries] at (2,4.1) {False warnings};
\node[font=\sffamily\scriptsize,text=black!65] at (2,3.75) {Lower is better};
\draw[black!12] (0.35,0.0) -- (4.1,0.0);
\node[anchor=east] at (0.25,0.0) {0\%};
\draw[black!12] (0.35,1.6) -- (4.1,1.6);
\node[anchor=east] at (0.25,1.6) {50\%};
\draw[black!12] (0.35,3.2) -- (4.1,3.2);
\node[anchor=east] at (0.25,3.2) {100\%};
\fill[figcolor0] (0.7,0) rectangle (1.35,0.039384615384615386);
\node[anchor=south] at (1.025,0.09938461538461538) {4/325};
\node[anchor=north] at (1.025,-.15) {R};
\fill[figcolor1] (1.8499999999999999,0) rectangle (2.5,0.384);
\node[anchor=south] at (2.175,0.444) {39/325};
\node[anchor=north] at (2.175,-.15) {2D};
\fill[figcolor2] (3.0,0) rectangle (3.65,0.36430769230769233);
\node[anchor=south] at (3.325,0.42430769230769233) {37/325};
\node[anchor=north] at (3.325,-.15) {3D};
\end{scope}
\begin{scope}[xshift=10.0cm]
\node[font=\sffamily\small\bfseries] at (2,4.1) {Assessment coverage};
\node[font=\sffamily\scriptsize,text=black!65] at (2,3.75) {Read alongside errors};
\draw[black!12] (0.35,0.0) -- (4.1,0.0);
\node[anchor=east] at (0.25,0.0) {0\%};
\draw[black!12] (0.35,1.6) -- (4.1,1.6);
\node[anchor=east] at (0.25,1.6) {50\%};
\draw[black!12] (0.35,3.2) -- (4.1,3.2);
\node[anchor=east] at (0.25,3.2) {100\%};
\fill[figcolor0] (0.7,0) rectangle (1.35,2.6698224852071006);
\node[anchor=south] at (1.025,2.7298224852071007) {282/338};
\node[anchor=north] at (1.025,-.15) {R};
\fill[figcolor1] (1.8499999999999999,0) rectangle (2.5,2.2059171597633136);
\node[anchor=south] at (2.175,2.2659171597633136) {233/338};
\node[anchor=north] at (2.175,-.15) {2D};
\fill[figcolor2] (3.0,0) rectangle (3.65,2.18698224852071);
\node[anchor=south] at (3.325,2.2469822485207103) {231/338};
\node[anchor=north] at (3.325,-.15) {3D};
\end{scope}
\node[font=\sffamily\small,align=center,text width=14cm] at (7,-.95) {R: reference detector \quad 2D: SAM projected 2D \quad 3D: SAM inferred 3D};
\end{tikzpicture}
\end{paperdiagram}
\caption{Stance outcomes: 13 faults and 325 acceptable endpoints; one unresolved endpoint excluded. R: reference; 2D/3D: SAM alternatives.}
\label{fig:stance}
\end{figure}

Stance-depth detection misses most graded faults, and the alternatives add many false warnings (Figure~\ref{fig:stance}). Among 338 judged endpoints---13 faulty and 325 acceptable---the reference detects one fault, gives four false warnings and assesses 282 endpoints. Compact SAM2D and SAM3D alternatives detect two and one faults, respectively, with 39 and 37 false warnings. One further endpoint is unresolved. A plausible explanation for the poor detection is that gi trousers obscure knee bend in a single view, while stance length and camera angle also affect apparent depth. The experiments did not isolate these measurement effects from the limited variety of graded faults. Stance coaching remains disabled.

Ten of the thirteen faults come from P04 takes03/04; the other three come from one P03 and two P05 takes. Thus, five recordings from three people supply all fault evidence, with most concentrated in two takes. These results use my revised depth grades; the older reference result is recorded in Appendix~\ref{app:dataset-history}.

A separate preregistered comparison on older labels also found no benefit from inferred 3D for stance depth. SAM inferred3D scored 14.32 percentage points below SAM projected2D in mean-person balanced success on 339 historical depth cells (14 faults and 325 acceptable examples). For each person with both classes, this metric averages fault-detection and correct-acceptance rates with abstentions included in both denominators, then averages across people. It therefore penalizes withholding judgment. The labels and models differ from the revised comparison above.

\subsection{Continuous integration}\label{continuous-integration}

The evaluated prototype predates the matched punch comparison and the low-hikite selection. It uses the earlier 41-label pose punch head and generic-hikite heads. Tables~\ref{tab:punch-shared} and~\ref{tab:height-reconciliation} describe the later comparisons, not the prototype's accuracy. The replay combines the earlier heads with movement context and experimental targets on one video timeline. Running neural inference again on 2,549 frames from three recordings reproduced its punch/hikite decisions and movement phases. The earlier detection-only run on an Apple M2 had a median of 23.53 ms and p95 of 41.59 ms per frame. That timing includes decoding and combined detection. It excludes correction-target processing, model loading, camera capture, network transfer and browser rendering.

An earlier browser run displayed 843 of 863 source frames, with 35.3 ms median and 55.9 ms p95 capture-to-display age. Four warning frames belonged to an accepted interval, and a known low punch was uncaptured. Replaying the captured images reproduced all transmitted predictions.

\section{Discussion and limitations}\label{discussion-and-conclusion}

Correction targets have less validation than fault detection. I endorsed six displayed heights across five development participants, but these point judgments do not determine the width of an acceptable range. Automatic source-video replay delivers the endorsed height on two selected examples. The three-video replay produces 52 overlays, which have not all been graded for correction accuracy. Input sensitivity also affects whether an overlay appears (Appendix~\ref{browser-correction-followup}).

All current criterion results measure agreement with my labels. On the earlier episode task, two assessors agreed on 65 of 83 paired judgments (78.31\%), with Cohen's $\kappa=0.428$. The new frame-level rubric has only one assessor, so its inter-rater agreement and annotation-noise ceiling are unknown. Some labels were revised after I inspected model outputs, which can favor the inspected model on those targets even with whole-person folds.

The data also limit what these results can establish. Missing per-take intent prevents separate estimates for prompted and naturally occurring faults, and rank cannot resolve whether a natural deviation reflects a fault or a style difference from the rubric. New participants, per-take intent recorded at collection and a second grader using the frame-level rubric would make the next evaluation more informative than further tuning on these repeatedly inspected examples.

The prototype demonstrates how punch and hikite feedback can share a video timeline, but it runs earlier models and leaves stance unassessed. Hand-to-torso distance is also outside the feedback scope. Evaluating the updated models under intended capture conditions should measure missed faults, false warnings, correction coverage and capture-to-display latency together. The present evidence does not validate iPhone coaching or whole-kata assessment.

\section{Conclusion}\label{conclusion}

A gated wrist-height signal supports useful punch-height assessment on this small development set. Model complexity does not improve reviewed-unit accuracy, although adding one 3D coordinate reduces false-warning frames in two accepted sequences. Low-hikite detection is promising, but its best-of-seven result relies on fault examples from only two takes. Stance-depth detection fails to provide useful fault coverage and remains disabled. The next evaluation should recruit new participants and obtain a second rater on the frame-level rubric before assessing the updated models in continuous coaching.

\appendix

\section{Reproducibility}\label{reproducibility-and-author-verification}

The source-only code package includes the main training and evaluation scripts, runtime, web interface, figure sources and synthetic tests. Its README identifies the entry points for the punch, hikite and readiness comparisons. Private media, assessment stores, cached features, trained weights and experiment records are excluded, as are historical side experiments. Research scripts require the original private inputs and records, so the archive is not a standalone end-to-end training demonstration. The full research records retain settings, source hashes, label versions, fitted parameters and numerical checks; replay checks compare source pixels, causal histories and reconstructed outputs.

The low-hikite histogram gradient-boosting model uses 400 iterations, learning rate 0.05, depth two, four leaves, minimum leaf size five and L2 regularization three.

\section{Recent returning-hand annotation reconciliation}\label{app:height-reconciliation}
The historical generic-hikite audit detected 12/14 low hands, missed one and withheld one. Of 51 acceptable moments it warned once, accepted 49 and withheld one. Four faults had unknown subtype.

P05 take06 frame 156 and P03 take05 frame 372 were corrected to \emph{not too low}. Both images precede older disputed targets by two frames. The revised label set has 13 low-hand, 57 not-low and six unknown judgments.

Body-wrist and finger-base heights were compared with depth-one CART, person-held folds, train-only scaling and class/person weights. Table~\ref{tab:height-reconciliation} replaces the earlier 13/15 headline.

\begin{table}[htbp]\centering\small
\begin{tabular}{p{.50\linewidth}rrr}\toprule
Model / availability & Detected & False warnings & Unassessed \\ \midrule
Frozen finger-base stump & 12/13 & 2/57 & 4/70 \\
Refitted finger-base stump & 10/13 & 1/57 & 3/70 \\
Refitted stump, four-sample gate & 10/13 & 1/57 & 4/70 \\
Arm/history logistic, same gate & 7/13 & 3/57 & 6/70 \\
History24 tree, conditional vote & 12/13 & 1/57 & 4/70 \\
Same vote, updated applicability gate & 12/13 & 1/57 & 5/70 \\
Same vote, probabilistic context map & 12/13 & 1/57 & 2/70 \\
\bottomrule\end{tabular}
\caption{Low-hand alternatives on 70 known targets. Six unknown labels are excluded. Probabilistic mapping recovers coverage without changing detection.}
\label{tab:height-reconciliation}
\end{table}

Adding 24 history features to logistic regression did not improve its matched control.

\subsection{Conditional voting and assessment applicability}\label{app:applicability-update}
Conditional voting thresholds each position's low-hand fault score at 0.5 and sums its movement weight for that vote. Continuous composition uses unthresholded fault scores. Both leave unsupported weight unknown. Voting raises detections from 10 to 12 (Table~\ref{tab:height-reconciliation}) without producing calibrated probabilities.

The applicability update uses pretrained V-JEPA 2.1 features: 16 causal samples, global and rectangular upper-body regions, and 6,144 features~\cite{vjepa212026}. Six held-person logistic fits use training-only scaling/PCA16, $C=0.1$, class/person weights and threshold 0.5. Its 80 moments distinguish 11 direct timing answers from 69 quality-derived proxies.

Both gates withhold judgments on 4/6 transitions, fail to withhold one not-applicable moment and retain 4/4 assessable moments. The update lowers coverage from 66/70 to 65/70 without detection gain and was not installed. Transition and applicability remain distinct targets.

\subsection{Context mapping and offline rest filtering}\label{app:rest-filter}
The probabilistic mapping learned from training data raises coverage from 66/70 to 68/70, retaining 12/13 detections and 1/57 false warnings.

A pose-plus-V-JEPA rest gate reduces warning frames from 305 to 169 across four recordings. All 143 changed decisions are ungraded. Predictions on existing graded quality and timing examples remain unchanged, and four reviewed P03 finishing actions are incorrectly classified as rest. Without grades for the changed decisions, the reduction in warnings cannot establish an accuracy gain. The offline gate is not used to suppress other criteria.

\subsection{Historical hand-specific timing check}\label{app:hand-specific-timing}
This later 69-target comparison uses 13 named-hand timing judgments and six held-person fits. Detection falls from 9/13 to 8/13, false warnings remain 1/56, and coverage rises from 51/69 to 54/69. Although the model withholds judgment on both newly reviewed waits, it loses two prior warnings and recovers only one, so the candidate is rejected. The preceding 70-target table uses an earlier label set.

\section{Later inference candidate and streaming limits}\label{app:inference-candidate}
The camera candidate fits the six development people and combines movement, punch and low-hikite models. Stance coaching is deferred. A repair to missing-frame invalidation restored five punch warnings in 843 saved captures, one on a graded fault. A later 691-capture replay reproduced all outputs. Of 317 scheduled hikite checks, 309 arrived: 219 were assessed, 62 had insufficient probability assigned to supported movements, 27 lacked quality features and one had split votes.

The local sample viewer displays punch, hikite and experimental stance outputs on one video, with leg overlays showing measured geometry. This viewer is separate from the camera application.

\section{Dataset and assessor history}\label{app:dataset-history}

Earlier experiments use different annotation sets: the punch visual-fusion comparison has 41 points (16 faulty, 25 acceptable), closing-hikite has 69 cells (18 faulty, 51 acceptable) within 1,045 criterion cells, and the earlier timing experiment has 350 observations across 12 events. These sets overlap and should not be combined with the main comparison counts. The earlier stance reference detects 2/14 faults under the older grades; the revised result in the main text uses 13 faults.

The October 25 prospective evaluation froze a twelve-member pose LSTM before P08's grades were available. It matched the second reviewer's episode-global judgments on 27/42 episodes (64.29\%): nine of 24 faults detected and all 18 acceptable episodes accepted. The earlier task used coarse episode judgments. Its result is reported separately because the current evaluation concerns specific frames and criteria.

The earlier P03 overlap contains 83 binary pairs: 53 both acceptable, 12 both faulty and 18 disagreements (65/83 (78.31\%) agreement; $\kappa=0.428$).

\section{Additional model comparisons}\label{app:additional-comparisons}

The main comparison uses the original 52-label set. Later exact-frame corrections mark P06 take03 frame 229 and P07 take03 frame 178 too low. Rescoring unchanged predictions gives pose/2D--3D/cutoff detection of 42/46, 45/46, 45/46, false warnings of 10/71, 7/71, 15/71, and correct assessments of 100/114, 106/114, 98/114. This analysis changes only the labels and keeps the predictions identical. P07's training label is also superseded. P06's previously acceptable sequence now has mixed frame labels, preventing a direct current-label interpretation of the original unit scores.

The superseded unmatched comparison used 41/52/50 training labels and scored 41/51, 45/51 and 47/51 for pose, hybrid and cutoff. The pose--hybrid difference had $p=0.388$ and a descriptive person-bootstrap interval of $-8.70$ to $+21.43$ points. The matched comparison replaces it.

The duration hybrid uses 117 rows from 52 events, event-weighted scaling and class/person/event-balanced loss, with fixed logistic regularization and threshold.

Retraining the original 41 identities with their revised labels preserves 21/24 unit detections but raises false warnings from 7/28 to 8/28. Table~\ref{tab:weighting} compares loss weighting and missing-history augmentation on the same 117 labels, with fixed preprocessing, regularization, threshold and folds. Augmented views divide each frame's loss weight rather than add labels. All arms assess 51/52 units.

\begin{table}[htbp]
\centering\small
\begin{tabular}{@{}llrr@{}}
\toprule
Loss weighting & Training views & Faults /24 & False warnings /28\\
\midrule
Class/person/event & Clean & 21 & 7\\
Equal person/event & Clean & 22 & 6\\
Class/person/event & Missing-history & 22 & 7\\
Equal person/event & Missing-history & 21 & 6\\
\bottomrule
\end{tabular}
\caption{Fixed weighting and augmentation comparison. Twelve equal-person fold models were verified against twelve reused controls. Augmented views divide existing loss weight.}
\label{tab:weighting}
\end{table}

The duration hybrid scores 47/51 on selected points but 45/51 on grouped sequences: shorter warning intervals need not correct sequence errors.

\begin{figure}[htbp]
\centering
\begin{paperdiagram}
\begin{tikzpicture}[x=1cm,y=1cm,font=\sffamily\scriptsize]
\node[anchor=west,font=\sffamily\small\bfseries] at (-2.9,3.5) {Observed sequence: P01, take 01};
\node at (0.52,2.9) {153};
\node at (1.62,2.9) {154};
\node at (2.72,2.9) {155};
\node at (3.82,2.9) {156};
\node at (4.92,2.9) {157};
\node at (6.02,2.9) {158};
\node at (7.12,2.9) {159};
\node at (8.22,2.9) {160};
\node at (9.32,2.9) {161};
\node at (10.42,2.9) {162};
\node[anchor=east] at (-.15,2.9) {Source frame};
\node[anchor=east] at (-.15,2.10) {Human timing};
\filldraw[fill=figcolor1!12,draw=black!25] (0.00,1.79) rectangle ++(1.04,.62);
\node (case-timing-153) at (0.52,2.10) {Ready};
\filldraw[fill=figcolor1!12,draw=black!25] (1.10,1.79) rectangle ++(1.04,.62);
\node (case-timing-154) at (1.62,2.10) {Ready};
\filldraw[fill=figcolor1!12,draw=black!25] (2.20,1.79) rectangle ++(1.04,.62);
\node (case-timing-155) at (2.72,2.10) {Ready};
\filldraw[fill=figcolor1!12,draw=black!25] (3.30,1.79) rectangle ++(1.04,.62);
\node (case-timing-156) at (3.82,2.10) {Ready};
\filldraw[fill=figcolor1!12,draw=black!25] (4.40,1.79) rectangle ++(1.04,.62);
\node (case-timing-157) at (4.92,2.10) {Ready};
\filldraw[fill=black!12,draw=black!25] (5.50,1.79) rectangle ++(1.04,.62);
\node (case-timing-158) at (6.02,2.10) {Outside};
\filldraw[fill=black!12,draw=black!25] (6.60,1.79) rectangle ++(1.04,.62);
\node (case-timing-159) at (7.12,2.10) {Outside};
\filldraw[fill=black!12,draw=black!25] (7.70,1.79) rectangle ++(1.04,.62);
\node (case-timing-160) at (8.22,2.10) {Outside};
\filldraw[fill=black!12,draw=black!25] (8.80,1.79) rectangle ++(1.04,.62);
\node (case-timing-161) at (9.32,2.10) {Outside};
\filldraw[fill=black!12,draw=black!25] (9.90,1.79) rectangle ++(1.04,.62);
\node (case-timing-162) at (10.42,2.10) {Outside};
\node[anchor=east] at (-.15,1.20) {Human punch grade};
\filldraw[fill=figcolor1!12,draw=black!25] (0.00,0.89) rectangle ++(1.04,.62);
\node (case-quality-153) at (0.52,1.20) {OK};
\filldraw[fill=figcolor1!12,draw=black!25] (1.10,0.89) rectangle ++(1.04,.62);
\node (case-quality-154) at (1.62,1.20) {OK};
\filldraw[fill=figcolor1!12,draw=black!25] (2.20,0.89) rectangle ++(1.04,.62);
\node (case-quality-155) at (2.72,1.20) {OK};
\filldraw[fill=figcolor1!12,draw=black!25] (3.30,0.89) rectangle ++(1.04,.62);
\node (case-quality-156) at (3.82,1.20) {OK};
\filldraw[fill=figcolor1!12,draw=black!25] (4.40,0.89) rectangle ++(1.04,.62);
\node (case-quality-157) at (4.92,1.20) {OK};
\filldraw[fill=black!5,draw=black!25] (5.50,0.89) rectangle ++(1.04,.62);
\node (case-quality-158) at (6.02,1.20) {?};
\filldraw[fill=black!5,draw=black!25] (6.60,0.89) rectangle ++(1.04,.62);
\node (case-quality-159) at (7.12,1.20) {?};
\filldraw[fill=black!5,draw=black!25] (7.70,0.89) rectangle ++(1.04,.62);
\node (case-quality-160) at (8.22,1.20) {?};
\filldraw[fill=black!5,draw=black!25] (8.80,0.89) rectangle ++(1.04,.62);
\node (case-quality-161) at (9.32,1.20) {?};
\filldraw[fill=black!5,draw=black!25] (9.90,0.89) rectangle ++(1.04,.62);
\node (case-quality-162) at (10.42,1.20) {?};
\node[anchor=east] at (-.15,0.10) {Reference (41 labels)};
\filldraw[fill=black!3,draw=black!25] (0.00,-0.21) rectangle ++(1.04,.62);
\node (case-retained-153) at (0.52,0.10) {Q};
\filldraw[fill=black!3,draw=black!25] (1.10,-0.21) rectangle ++(1.04,.62);
\node (case-retained-154) at (1.62,0.10) {Q};
\filldraw[fill=black!3,draw=black!25] (2.20,-0.21) rectangle ++(1.04,.62);
\node (case-retained-155) at (2.72,0.10) {Q};
\filldraw[fill=black!3,draw=black!25] (3.30,-0.21) rectangle ++(1.04,.62);
\node (case-retained-156) at (3.82,0.10) {Q};
\filldraw[fill=black!3,draw=black!25] (4.40,-0.21) rectangle ++(1.04,.62);
\node (case-retained-157) at (4.92,0.10) {Q};
\filldraw[fill=black!3,draw=black!25] (5.50,-0.21) rectangle ++(1.04,.62);
\node (case-retained-158) at (6.02,0.10) {Q};
\filldraw[fill=black!3,draw=black!25] (6.60,-0.21) rectangle ++(1.04,.62);
\node (case-retained-159) at (7.12,0.10) {Q};
\filldraw[fill=figcolor2!25,draw=black!25] (7.70,-0.21) rectangle ++(1.04,.62);
\node (case-retained-160) at (8.22,0.10) {W};
\filldraw[fill=figcolor2!25,draw=black!25] (8.80,-0.21) rectangle ++(1.04,.62);
\node (case-retained-161) at (9.32,0.10) {W};
\filldraw[fill=black!15,draw=black!25] (9.90,-0.21) rectangle ++(1.04,.62);
\node (case-retained-162) at (10.42,0.10) {--};
\node[anchor=east] at (-.15,-0.80) {Pair-model average};
\filldraw[fill=black!3,draw=black!25] (0.00,-1.11) rectangle ++(1.04,.62);
\node (case-pair_pose-153) at (0.52,-0.80) {Q};
\filldraw[fill=figcolor2!25,draw=black!25] (1.10,-1.11) rectangle ++(1.04,.62);
\node (case-pair_pose-154) at (1.62,-0.80) {W};
\filldraw[fill=figcolor2!25,draw=black!25] (2.20,-1.11) rectangle ++(1.04,.62);
\node (case-pair_pose-155) at (2.72,-0.80) {W};
\filldraw[fill=figcolor2!25,draw=black!25] (3.30,-1.11) rectangle ++(1.04,.62);
\node (case-pair_pose-156) at (3.82,-0.80) {W};
\filldraw[fill=figcolor2!25,draw=black!25] (4.40,-1.11) rectangle ++(1.04,.62);
\node (case-pair_pose-157) at (4.92,-0.80) {W};
\filldraw[fill=figcolor2!25,draw=black!25] (5.50,-1.11) rectangle ++(1.04,.62);
\node (case-pair_pose-158) at (6.02,-0.80) {W};
\filldraw[fill=figcolor2!25,draw=black!25] (6.60,-1.11) rectangle ++(1.04,.62);
\node (case-pair_pose-159) at (7.12,-0.80) {W};
\filldraw[fill=figcolor2!25,draw=black!25] (7.70,-1.11) rectangle ++(1.04,.62);
\node (case-pair_pose-160) at (8.22,-0.80) {W};
\filldraw[fill=figcolor2!25,draw=black!25] (8.80,-1.11) rectangle ++(1.04,.62);
\node (case-pair_pose-161) at (9.32,-0.80) {W};
\filldraw[fill=black!15,draw=black!25] (9.90,-1.11) rectangle ++(1.04,.62);
\node (case-pair_pose-162) at (10.42,-0.80) {--};
\draw[dashed,black!55] (5.47,2.55)--(5.47,-1.2);
\node[align=center,text width=13cm] at (4,-1.8) {Q: assessed, no warning \quad W: warning \quad --: withheld \quad ?: quality unknown};
\end{tikzpicture}
\end{paperdiagram}
\caption{Selected failure: frames 153--157 are acceptable, but the pair-model average warns at 154--157. Frames 158--162 are outside the interval, with unknown quality. Q denotes no warning; both models assess some outside moments.}
\label{fig:unit-aggregation}
\end{figure}
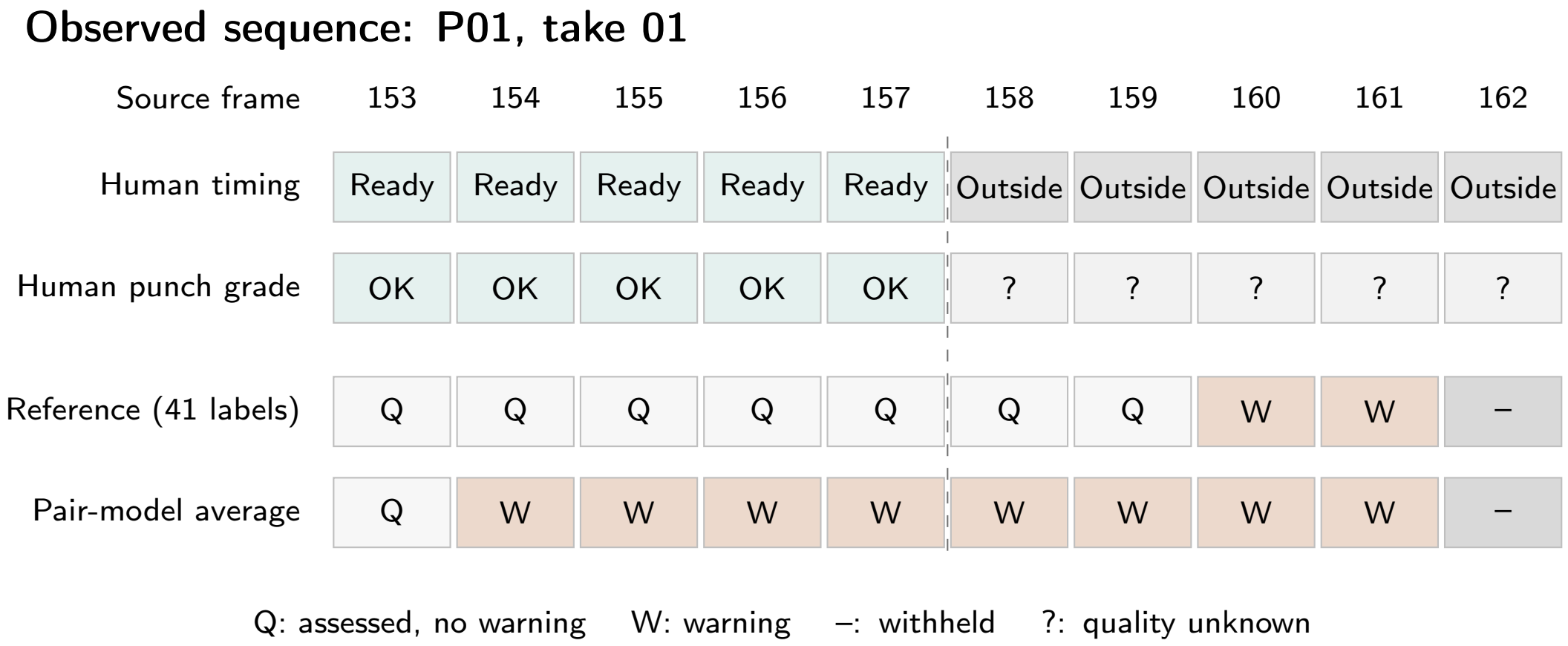

Figure~\ref{fig:unit-aggregation} shows one failure sequence. The pair-model average combines five pose models, each excluding the queried person and one other person, with the reference timing gate. False warnings persist at frames 154--157.

Across 24,998 frames from 28 recordings, the duration hybrid produces fewer warning runs but more warning frames (Table~\ref{tab:duration-stream}), adds two known-outside warnings, removes one and misses a previously detected fault.

\begin{table}[htbp]
\centering\small
\begin{tabular}{@{}lrr@{}}
\toprule
Stream measure & Reference (41 labels) & Duration hybrid\\
\midrule
Assessed frames /24,998 & 799 & 799\\
Warning frames & 376 & 403\\
Contiguous warning runs & 84 & 49\\
Warnings at known outside moments & 18 & 19\\
Warnings with unknown quality & 322 & 353\\
Binary switches /735 adjacent assessed pairs & 92 & 28\\
\bottomrule
\end{tabular}
\caption{Models evaluated on the same development videos and gate, without refitting. Runs require consecutive source frames; most warnings lack quality labels.}
\label{tab:duration-stream}
\end{table}

\section{Implementation and input sensitivity}\label{app:implementation}
\subsection{Software and implementation}\label{software-and-implementation}

ONNX Runtime supplies CoreML/CPU inference sessions, OpenCV decodes video, rtmlib handles pose preprocessing, and NumPy supplies geometry operations~\cite{onnxcoreml,onnxpython,opencvvideo,rtmlib,numpynorm}. Earlier Savitzky--Golay code remains in the research repository but is not part of causal runtime smoothing~\cite{scipysavgol}. Evaluation uses grouped folds and training-only transformations~\cite{sklearncv,sklearnpitfalls}. Browser video-frame callbacks synchronize overlays with captures, and camera access requires user action~\cite{mdnframe,mdnmedia}.

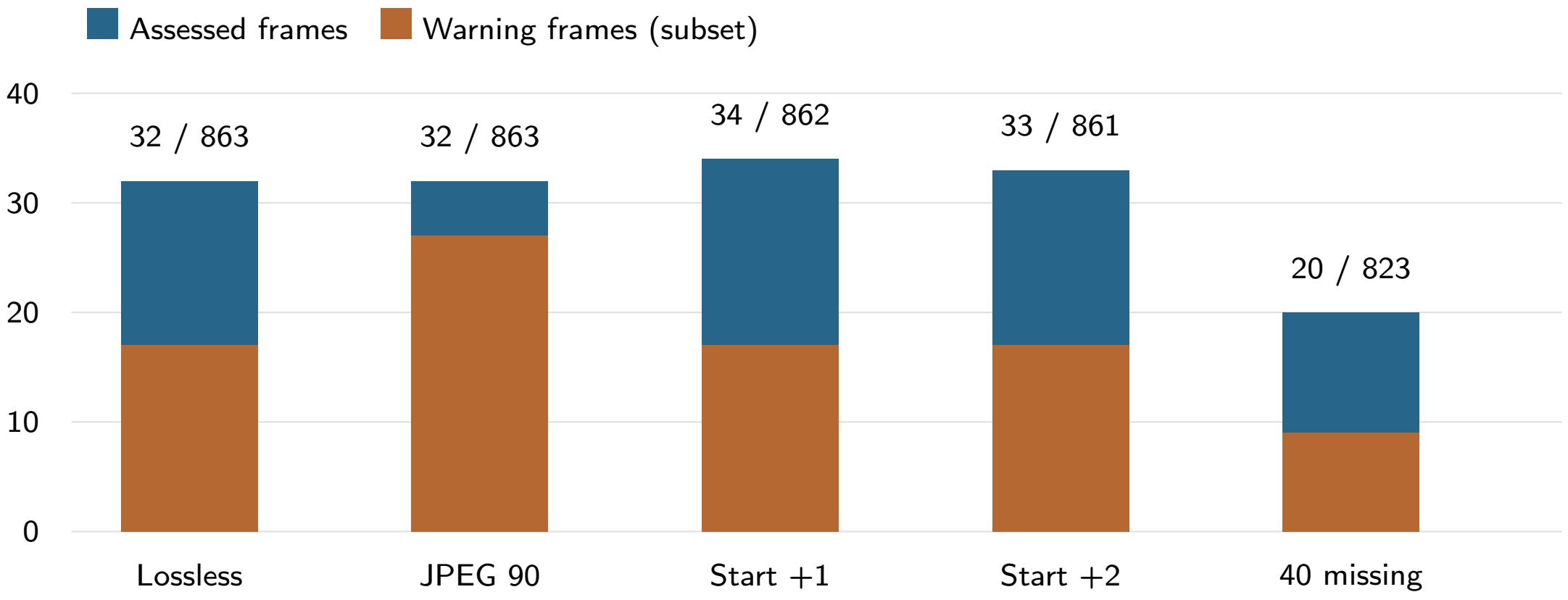
\begin{figure}[htbp]\centering
\begin{paperdiagram}
\begin{tikzpicture}[x=1cm,y=.1cm,font=\sffamily\scriptsize]
\draw[black!12] (0,0)--(13.6,0);\node[anchor=east] at (-.15,0) {0};
\draw[black!12] (0,10)--(13.6,10);\node[anchor=east] at (-.15,10) {10};
\draw[black!12] (0,20)--(13.6,20);\node[anchor=east] at (-.15,20) {20};
\draw[black!12] (0,30)--(13.6,30);\node[anchor=east] at (-.15,30) {30};
\draw[black!12] (0,40)--(13.6,40);\node[anchor=east] at (-.15,40) {40};
\fill[figcolor0] (0.45,0) rectangle (1.7,32);
\fill[figcolor2] (0.45,0) rectangle (1.7,17);
\node[anchor=south] at (1.075,33) {32 / 863};
\node[anchor=north] at (1.075,-1.5) {Lossless};
\fill[figcolor0] (3.1,0) rectangle (4.35,32);
\fill[figcolor2] (3.1,0) rectangle (4.35,27);
\node[anchor=south] at (3.725,33) {32 / 863};
\node[anchor=north] at (3.725,-1.5) {JPEG 90};
\fill[figcolor0] (5.75,0) rectangle (7.0,34);
\fill[figcolor2] (5.75,0) rectangle (7.0,17);
\node[anchor=south] at (6.375,35) {34 / 862};
\node[anchor=north] at (6.375,-1.5) {Start +1};
\fill[figcolor0] (8.399999999999999,0) rectangle (9.649999999999999,33);
\fill[figcolor2] (8.399999999999999,0) rectangle (9.649999999999999,17);
\node[anchor=south] at (9.024999999999999,34) {33 / 861};
\node[anchor=north] at (9.024999999999999,-1.5) {Start +2};
\fill[figcolor0] (11.049999999999999,0) rectangle (12.299999999999999,20);
\fill[figcolor2] (11.049999999999999,0) rectangle (12.299999999999999,9);
\node[anchor=south] at (11.674999999999999,21) {20 / 823};
\node[anchor=north] at (11.674999999999999,-1.5) {40 missing};
\node[anchor=west] at (0,46) {\textcolor{figcolor0}{\rule{8pt}{8pt}} Assessed frames\quad \textcolor{figcolor2}{\rule{8pt}{8pt}} Warning frames (subset)};
\end{tikzpicture}
\end{paperdiagram}
\caption{Capture sensitivity on one recording. Labels show assessed/processed frames; orange shows warnings. JPEG and omission settings are controlled proxies for browser capture.}
\label{fig:capture}
\end{figure}

Figure~\ref{fig:capture} shows a separate fixed-input diagnostic without refitting or threshold changes. Lossless input reproduced the reference. OpenCV JPEG at quality 90 preserved 32 punch assessments but changed ten states, raising warning frames from 17 to 27. Starting one or two frames later produced 34 or 33 assessments. Removing 40 prespecified frames reduced assessments to 20. The predictions are sensitive to input encoding and missing frames. The codec and omission schedule are proxies rather than the browser's actual capture trace.

\subsection{Browser input and correction follow-up}\label{browser-correction-followup}

Follow-up experiments used 117 source-frame grades and two browser judgments. Pair-held-out ensembles averaged five models excluding the queried person, at threshold 0.5.

Only seven of 1,841 browser captures had exact-image judgments (Table~\ref{tab:browser-followup}). Pose/video fusion used training-only scaling and PCA16. Stacking combined their logits with participant exclusion at both levels.

\begin{table}[htbp]\centering\small
\begin{tabular}{@{}lrrrr@{}}\toprule
Model & Quality & Warnings & False & Withheld\\\midrule
Updated single head & 1/3 & 0/3 & 1/4 & 1/3\\
Causal-input ensemble & 3/3 & 2/3 & 1/4 & 1/3\\
Frozen 2D/3D hybrid & 3/3 & 2/3 & 1/4 & 1/3\\
Causal visual fusion & 2/3 & 2/3 & 0/4 & 1/3\\
Cross-fitted stacking & 1/3 & 1/3 & 0/4 & 1/3\\\bottomrule
\end{tabular}
\caption{Seven captures, two reused participants. Quality: pre-gate detections; warnings: delivered detections; false: acceptable captures warned; withheld: unassessed faults. One lacks visual history. Training label sets differ.}
\label{tab:browser-followup}
\end{table}

Visual fusion removes the reviewed false warning but detects 41/44 source faults with 9/73 false warnings, versus 43/44 and 12/73 for matched causal pose. Both withhold three acceptable frames. Stacking loses one recovered browser warning. Neither model was adopted because its gains on the small set of browser examples came with losses on the source-frame evaluation.

Replay reproduced original outputs before ensemble substitution. P05 frame 135 receives target y378.4 within the approved range 370--390, with P05 excluded from target training, but neighboring targets remain unvalidated. In a correction example, JPEG encoding removes one warning, showing that input changes can also suppress the opportunity to display a target.

\section{Measurement and evaluation diagrams}\label{app:measurement-diagrams}
\begin{figure}[htbp]
\centering
\begin{paperdiagram}
\begin{tikzpicture}[x=1cm,y=1cm,font=\sffamily\small,
 panel/.style={draw=black!35,rounded corners=2pt,align=center,text width=4.7cm,minimum height=.85cm},
 flow/.style={-{Stealth[length=2mm]},thick,draw=black!60}]
\node[font=\sffamily\small\bfseries] at (3.1,1) {Six whole-person folds};
\foreach \person [count=\i from 0] in {P01,P03,P04,P05,P06,P07}{
 \node at (1.05*\i+.5,.35) {\person};
 \node[anchor=east] at (-.15,-.75*\i-.35) {Fold \the\numexpr\i+1\relax};
 \foreach \j in {0,...,5}{
  \ifnum\i=\j
   \filldraw[fill=figcolor2!18,draw=figcolor2] (1.05*\j,-.75*\i-.65) rectangle ++(1,.6);
   \node at (1.05*\j+.5,-.75*\i-.35) {H};
  \else
   \filldraw[fill=figcolor0!9,draw=white] (1.05*\j,-.75*\i-.65) rectangle ++(1,.6);
   \node[text=figcolor0] at (1.05*\j+.5,-.75*\i-.35) {T};
  \fi
 }
}
\node[panel,draw=figcolor0,fill=figcolor0!5] (fit) at (10,-.5) {\textbf{T: training people}\\Fit preprocessing + model};
\node[panel] (freeze) at (10,-2) {Freeze transformations\\and fitted parameters};
\node[panel,draw=figcolor2,fill=figcolor2!5] (held) at (10,-3.5) {\textbf{H: held person}\\Evaluate held-person data};
\draw[flow] (fit)--(freeze);\draw[flow] (freeze)--(held);
\node[align=center,text width=13cm,font=\sffamily\footnotesize] at (6,-5) {Fold separation prevents within-fit person leakage.\\Repeated development on these people still limits independence.};
\end{tikzpicture}
\end{paperdiagram}
\caption{Person-held-out evaluation: each row excludes one person and their sources. H denotes that person. Preprocessing is fitted only on training rows.}
\label{fig:person-split}
\end{figure}
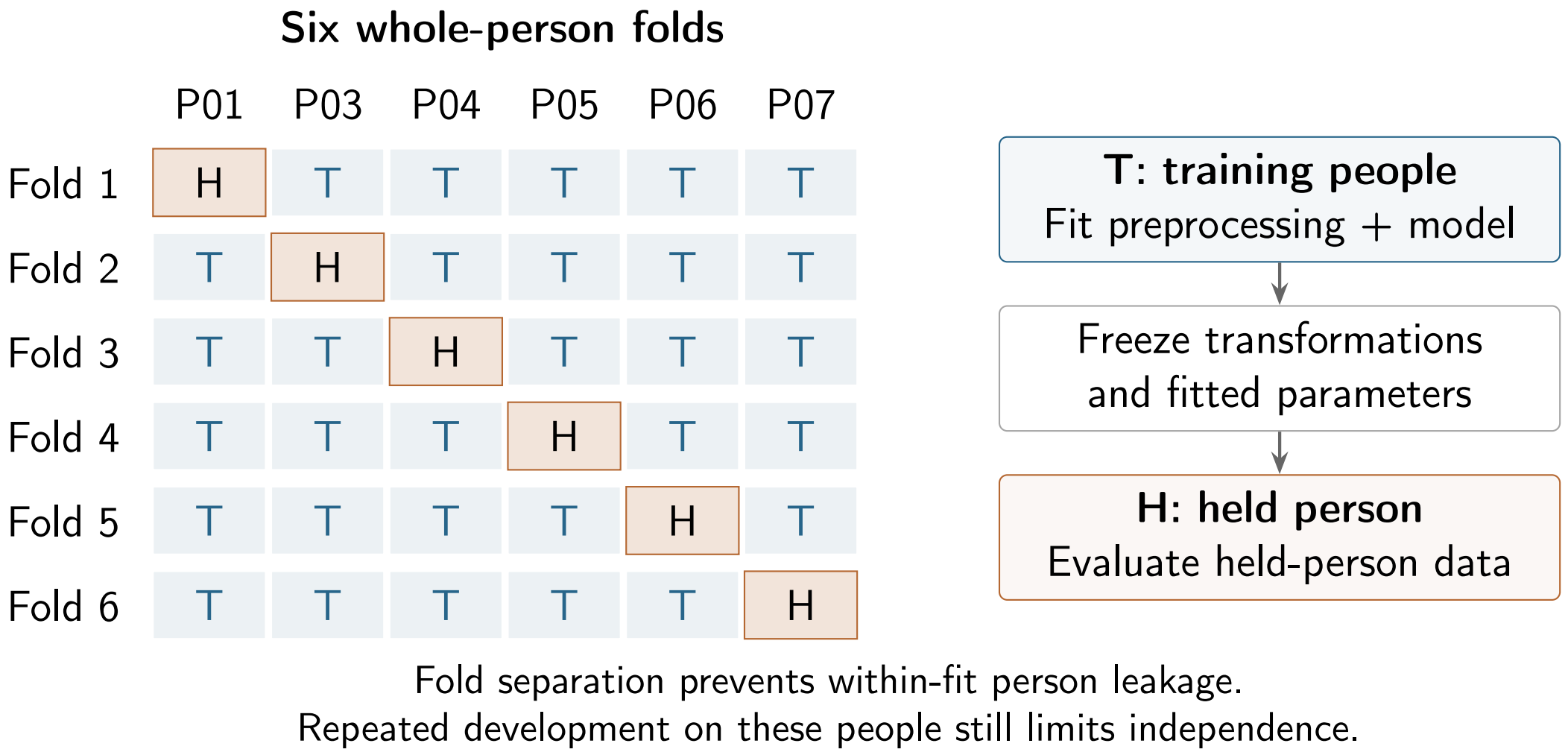

\begin{figure}[htbp]
\centering
\begin{paperdiagram}
\begin{tikzpicture}[x=1cm,y=1cm,font=\sffamily\small,
 limb/.style={draw=black!60,line width=1.4pt,line cap=round},
 measure/.style={<->,draw=figcolor0,thick}]
\node[font=\sffamily\bfseries] at (2.5,4.7) {Image-plane geometry};
\coordinate (head) at (1.5,3.65);
\coordinate (shoulder) at (1.5,3);
\coordinate (hip) at (1.5,1.55);
\coordinate (elbow) at (2.9,2.5);
\coordinate (wrist) at (4.25,2.85);
\draw[limb] (head) circle (.28);
\draw[limb] (1.5,3.37)--(shoulder)--(hip)--(.9,.35);
\draw[limb] (hip)--(2.5,.8)--(3,.35);
\draw[limb] (shoulder)--(elbow)--(wrist);
\draw[limb] (shoulder)--(.8,2.25)--(1.3,2.1);
\foreach \p in {shoulder,hip,elbow,wrist}{\fill[figcolor0] (\p) circle (.07);}
\node[anchor=east,font=\sffamily\scriptsize] at (1.3,3.04) {$S$};
\draw[dashed,black!35] (1.85,3.65)--(5.15,3.65);
\draw[dashed,black!35] (wrist)--(5.15,2.85);
\draw[measure] (4.95,2.85)--(4.95,3.65);
\node[anchor=west] at (5.1,3.25) {$\Delta y$};
\draw[measure] (.15,1.55)--(.15,3);
\node[anchor=east] at (0,2.3) {$s$};
\draw[figcolor2,thick] (3.384,2.626) arc[start angle=14.53,end angle=160.35,radius=.5];
\node[text=figcolor2] at (2.95,3.25) {$\theta$};
\node[anchor=north] at (4.25,2.65) {wrist};
\node[anchor=west] at (1.7,1.6) {hip center $H$};
\draw[-{Stealth},black!50] (5.85,4)--(5.85,3.4);
\node[anchor=south] at (5.85,4) {$y$};
\node[font=\sffamily\bfseries] at (10.2,4.7) {Features used by a learned head};
\node[draw=figcolor0,fill=figcolor0!5,rounded corners=2pt,
 text width=6.5cm,align=center,minimum height=1.35cm,font=\sffamily\footnotesize] (scale) at (10.2,3.25)
 {$\widetilde{P}_j=(P_j-H)/\max(s,1\,\mathrm{px})$\\[3pt]
 $s=\|S-H\|_2$; $S$: shoulder midpoint};
\node[draw=black!30,rounded corners=2pt,text width=6.5cm,align=center,minimum height=1.35cm,font=\sffamily\footnotesize] (measurements) at (10.2,1.35)
 {8 geometric measurements per observation\\Height, extension, angles,\\and body geometry};
\draw[-{Stealth},black!60,thick] (scale.south)--(measurements.north);
\draw[black!60,thick] (measurements.south)--(10.2,.35);
\draw[black!60,thick] (7.8,.35)--(12.6,.35);
\foreach \x/\name [count=\i] in {7.8/Current,9.4/Median,11/Std. dev.,12.6/Change}{
 \node[draw=figcolor0,fill=figcolor0!6,rounded corners=2pt,
 text width=1.35cm,minimum height=.85cm,inner xsep=2pt,align=center,font=\sffamily\scriptsize]
 (summary\i) at (\x,-.45) {\name\\8 features};
 \draw[-{Stealth},black!60,thick] (\x,.35)--(summary\i.north);
}
\node[text width=6.8cm,align=center] at (10.2,-1.5)
 {$4\times8=32$ inputs to the quality classifier};
\end{tikzpicture}
\end{paperdiagram}
\caption{Pose features: torso scale $s$, wrist-to-head displacement $\Delta y$ and elbow angle $\theta$. Eight measurements contribute four causal summaries each. Image $y$ increases downward.}
\label{fig:geometry}
\end{figure}
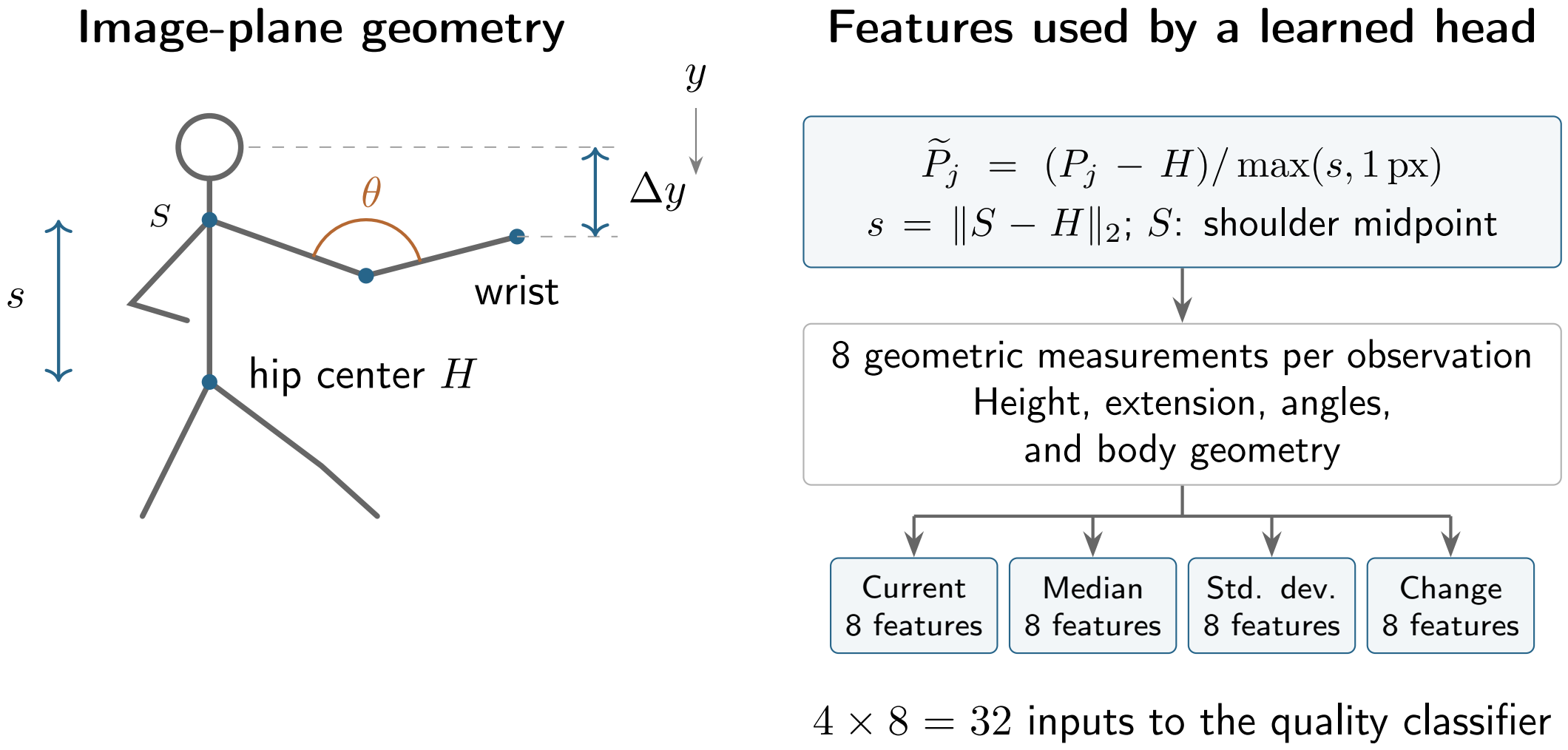

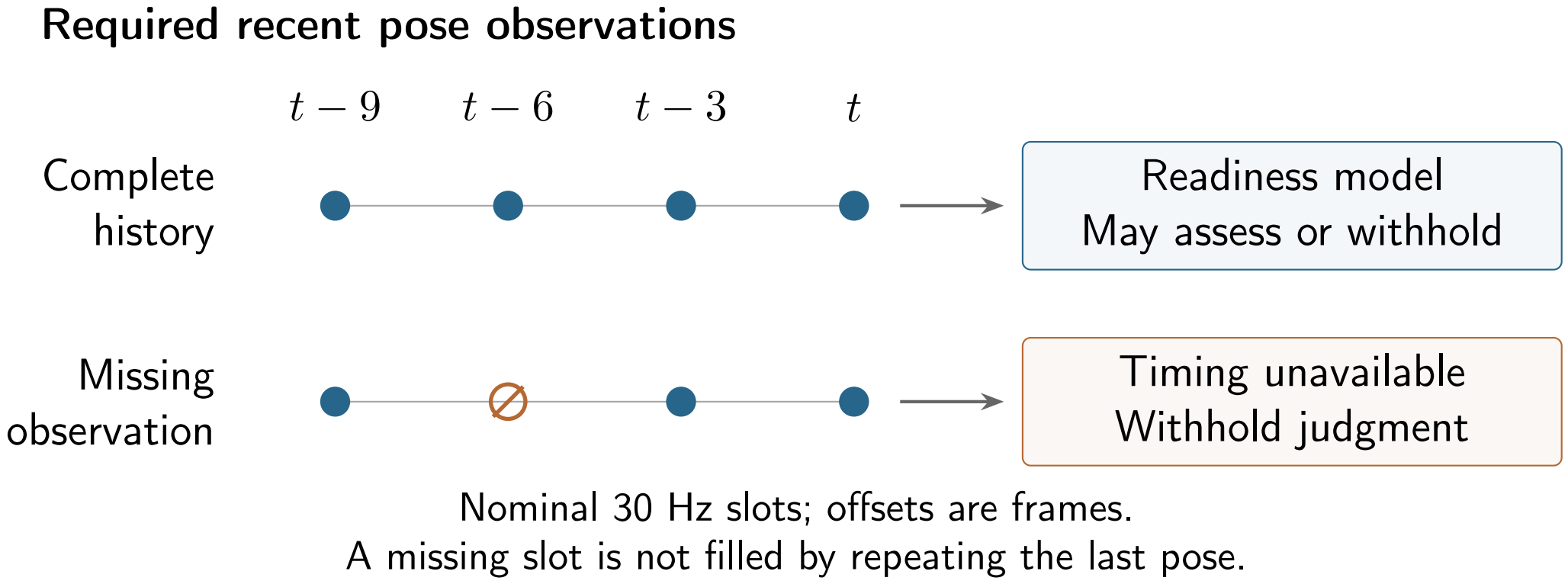
\begin{figure}[htbp]
\centering
\begin{paperdiagram}
\begin{tikzpicture}[x=1cm,y=1cm,font=\sffamily\small,
 flow/.style={-{Stealth[length=2mm]},thick,draw=black!60}]
\node[anchor=west,font=\sffamily\small\bfseries] at (0,2.9) {Required recent pose observations};
\foreach \x/\label in {2.7/{t-9},4.2/{t-6},5.7/{t-3},7.2/{t}}{
 \node at (\x,2.2) {$\label$};
}
\node[anchor=east,align=right] at (1.8,1.35) {Complete\\history};
\draw[black!35] (2.7,1.35)--(7.2,1.35);
\foreach \x in {2.7,4.2,5.7,7.2}{\fill[figcolor0] (\x,1.35) circle (.13);}
\draw[flow] (7.6,1.35)--(8.5,1.35);
\node[draw=figcolor0,fill=figcolor0!5,rounded corners=2pt,text width=4.4cm,align=center,minimum height=1cm] at (11,1.35) {Readiness model\\May assess or withhold};
\node[anchor=east,align=right] at (1.8,-.35) {Missing\\observation};
\draw[black!35] (2.7,-.35)--(7.2,-.35);
\foreach \x in {2.7,5.7,7.2}{\fill[figcolor0] (\x,-.35) circle (.13);}
\draw[figcolor2,line width=1pt] (4.2,-.35) circle (.15);
\draw[figcolor2,line width=1pt] (4.07,-.48)--(4.33,-.22);
\draw[flow] (7.6,-.35)--(8.5,-.35);
\node[draw=figcolor2,fill=figcolor2!5,rounded corners=2pt,text width=4.4cm,align=center,minimum height=1cm] at (11,-.35) {Timing unavailable\\Withhold judgment};
\node[align=center,text width=13cm,font=\sffamily\footnotesize] at (6.7,-1.5) {Nominal 30 Hz slots; offsets are frames.\\A missing slot is not filled by repeating the last pose.};
\end{tikzpicture}
\end{paperdiagram}
\caption{Punch timing: four observations support temporal features; context, measurement availability and learned readiness determine whether to assess.}
\label{fig:history-gate}
\end{figure}

\begin{figure}[htbp]\centering
\includegraphics[width=.98\linewidth]{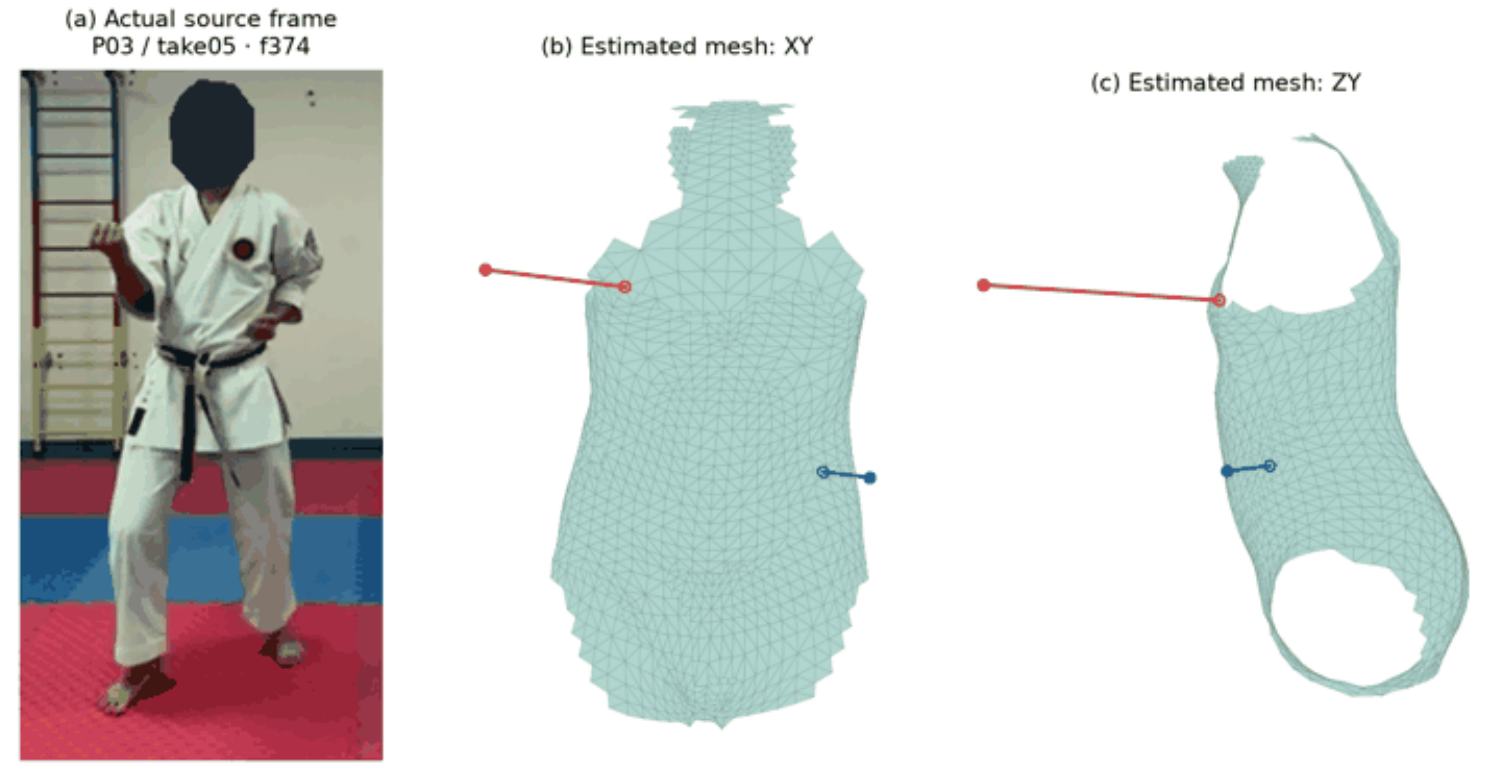}
\caption{Recorded frame and SAM 3D Body geometry. Panels (b--c) show orthographic torso/pelvis mesh subsets; lines connect hand-base proxies to nearest mesh points. The mesh and lines are model estimates. Faces are masked.}
\label{fig:participant-mesh}
\end{figure}

\section{AI assistance}\label{ai-assistance-and-draft-status}

I originated the project, led data collection and curation, and supplied the karate grading and domain judgments. OpenAI Codex~\cite{openaicodex} assisted with reviewing and correcting grammar, debugging and fixing bugs, and reviewing code clarity and optimization opportunities. It also helped with writing TikZ code for diagrams and tables and with LaTeX syntax. I directed the research and reviewed the results.

\end{document}